\pdfoutput=1
\documentclass[11pt, a4paper, logo]{lumia}

\usepackage[numbers,sort&compress]{natbib}
\definecolor{infrecred}{HTML}{D2071E}
\definecolor{abstrabg}{HTML}{FCDDDC}
\colorlet{abstradark}{infrecred}
\definecolor{reportaccent}{HTML}{BB0819}
\colorlet{reporttoc}{reportaccent}
\definecolor{cayenne}{HTML}{941100}
\hypersetup{allcolors=cayenne}
\definecolor{darkblue}{rgb}{0, 0, 0.5}
\definecolor{lightblue}{HTML}{D0CFEA}

\usepackage{xspace}
\newcommand*{\eg}{\textit{e.g.}\xspace}

\theoremstyle{plain}

\newtheorem*{proposition*}{Proposition}

\theoremstyle{definition}

\theoremstyle{definition}

\def\eqref#1{equation~\ref{#1}}

\makeatletter
\renewcommand{\eqref}[1]{\textup{\tagform@{\ref{#1}}}}
\DeclareRobustCommand\onedot{\futurelet\@let@token\@onedot}
\def\@onedot{\ifx\@let@token.\else.\null\fi\xspace}

\makeatother

\usepackage{graphicx}
\usepackage{float}
\usepackage{placeins}
\usepackage{xcolor}
\usepackage{algorithm}
\usepackage{algorithmic}
\usepackage{multirow}
\usepackage{array}
\usepackage{tabularx}
\usepackage{subcaption}
\usepackage{tikz}
\usetikzlibrary{calc,positioning,shapes,arrows.meta,fit,backgrounds}

\usepackage{listings}
\tcbuselibrary{listings,breakable,skins}

\usepackage{xurl}
\usepackage{booktabs}
\usepackage{amsfonts}
\usepackage{amsmath}
\usepackage{amssymb}
\usepackage{nicefrac}
\usepackage{microtype}
\usepackage{pdfpages}
\usepackage{makecell}
\usepackage{wrapfig}

\newcommand{\appendixsection}[1]{\section{#1}}
\newcommand{\appendixsubsection}[1]{\subsection{#1}}

\newcommand{\cmark}{\textcolor{green!55!black}{\ding{51}}}
\newcommand{\pmark}{\textcolor{orange!90!black}{\ensuremath{\bigcirc}}}
\newcommand{\nmark}{\textcolor{red!75!black}{\ding{55}}}

\renewcommand{\absfont}{\linespread{1.04}\fontsize{9.0}{10.6}\selectfont}

\setheadertext{ARC-AGI-3D}

\renewcommand{\titlefont}{\color{black}\normalfont\bfseries\fontsize{18.5}{21.5}\selectfont}
\title{ARC-AGI-3D: Benchmarking Task Execution from Abstract Goals in Simulated 3D Environments}

\setheadertitle{ARC-AGI-3D: Benchmarking Task Execution from Abstract Goals in Simulated 3D Environments}

\newcommand{\projectwebsiteurl}{https://www.cardinal-agi.com/benchmark/arc-agi-3d}

\author{\parbox{\textwidth}{\centering
    {\fontsize{9.0}{11.0}\selectfont\bfseries
      Haoyuan~Chen$^{ *,1,2}$ \quad
      Shuo~Liang$^{ *,3}$ \quad
      Hexin~Wang$^{ *,1}$\par}\vspace{0.16em}
    {\fontsize{8.5}{10.5}\selectfont\bfseries
      Yixing~Ma$^{4}$ \;\;
      Zhongjie~Lao$^{5}$ \;\;
      Hongzhan~Lin$^{5}$ \;\;
      Enqiao~Lu$^{6}$ \;\;
      Guangyang~Wu$^{7}$ \;\;
      Zeyu~Liang$^{8}$\par
      Meng~Luo$^{5}$ \;\;
      Jinchang~Zhang$^{9}$ \;\;
      Yanlin~Li$^{5}$ \;\;
      Jixian~Liu$^{3}$ \;\;
      Run~Liu$^{7}$ \;\;
      Bolong~Feng$^{7}$\par
      Yi~Zhang$^{10}$ \;\;
      Chongbin~Yu$^{3}$ \;\;
      Wangbo~Zhao$^{\dagger,11}$ \;\;
      Lei~Wang$^{\dagger,12}$ \;\;
      Jun~Cheng$^{12}$ \;\;
      Pengfei~Zhou$^{\dagger,5,1}$\par}\vspace{0.28em}
    {\fontsize{6.9}{8.6}\selectfont\normalfont
      $^{1}$InfRec \;\;
      $^{2}$University of the Chinese Academy of Sciences \;\;
      $^{3}$Xi'an University of Electronic Science and Technology\par
      $^{4}$University of California, Berkeley \;\;
      $^{5}$National University of Singapore \;\;
      $^{6}$The Chinese University of Hong Kong, Shenzhen\par
      $^{7}$Shanghai Jiao Tong University \;\;
      $^{8}$Jilin University \;\;
      $^{9}$Indiana University \;\;
      $^{10}$Friedrich-Alexander-Universit\"at Erlangen-N\"urnberg\par
      $^{11}$The Hong Kong University of Science and Technology \;\;
      $^{12}$Shenzhen Institutes of Advanced Technology, Chinese Academy of Sciences (CAS)\par}\vspace{0.55em}
    {\fontsize{7.8}{9.8}\selectfont\normalfont
      $^{*}$Equal contribution \quad
      $^{\dagger}$Corresponding authors \qquad
      \textcolor{reportaccent}{\faGlobe}\;\textbf{Project Page:} \href{\projectwebsiteurl}{\projectwebsiteurl}\par}\vspace{0.15em}
    {\fontsize{7.4}{9.4}\selectfont\normalfont
      \textcolor{reportaccent}{\faEnvelope}\;\textbf{Correspondence:}
      Wangbo~Zhao~(\href{mailto:wangbo.zhao96@gmail.com}{wangbo.zhao96@gmail.com}),\;
      Lei~Wang~(\href{mailto:lei.wang1@siat.ac.cn}{lei.wang1@siat.ac.cn}),\;
      Pengfei~Zhou~(\href{mailto:zpf4wp@outlook.com}{zpf4wp@outlook.com})\par}}}

\correspondingemail{}

\begin{document}

\begin{abstract}
How well can agents execute tasks from abstract goals through visual interaction in 3D environments? We introduce \textbf{ARC-AGI-3D}, a physics-based benchmark spanning 12 scenes, five domains, and 48 tasks (L1--L4) along two complementary axes: \textbf{two levels of instruction abstraction} and \textbf{two levels of robot control}. Each task pairs a \emph{standard} and an \emph{abstract} prompt under matched starts and predicates (96 variants), probing rule discovery, planning, memory, and emergencies. Along the control axis, the \textbf{High-Level} track pairs dual views, discrete navigation, and pose-conditioned \texttt{interact} under an energy budget to isolate cognitive decision-making, whereas the \textbf{Native} track provides a standardized open interface exposing base, joint, gripper, and sensor control across five simulated robots under contact-rich physics. In High-Level evaluations across ten configurations and 20 humans, the top agent solves 45.8\% of independent variants (44/96) versus 88.1\% for humans (846/960); visual exploration narrows the initial abstraction gap yet leaves execution loss for stronger agents, transfer varies across harnesses, and emergencies remain largely unsolved (4/240). For the Native track, privileged-state replay on Quanta X1 Pro/G confirms 48/48 fixed-start task solvability, stability, and deformable-mesh soundness, leaving autonomous visuomotor benchmarking as an open track.
\end{abstract}

\teaserfigure{%
\vskip-2pt
\centering
\includegraphics[width=\linewidth]{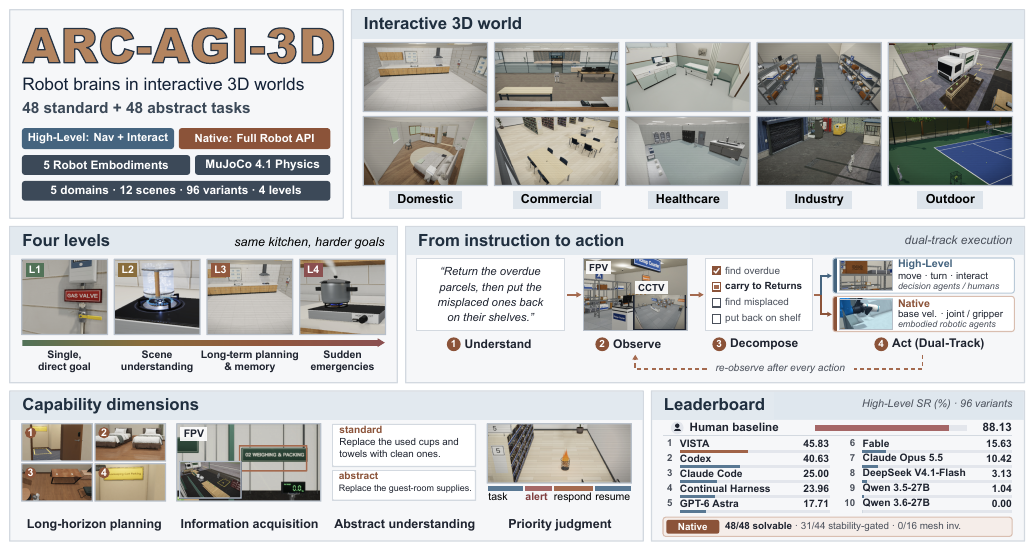}\par
{\captionsetup{hypcap=false,font=footnotesize,skip=3pt}
\captionof{figure}{\textbf{Overview of ARC-AGI-3D.} The benchmark spans 12 interactive 3D scenes across five everyday domains and four difficulty levels, pairing 48 standard and 48 abstract tasks across two complementary control tracks. The figure illustrates the scenes, dual-track execution workflow, capability dimensions, High-Level leaderboard, and Native-track physical verification.}
\label{fig:pic1}}}

\maketitle

\clearpage
\begingroup
\hypersetup{linkcolor=reporttoc,linktoc=section}
\small\linespread{0.94}\selectfont
\setlength{\parskip}{0pt}
\setcounter{tocdepth}{2}
\tableofcontents
\endgroup
\clearpage

\section{Introduction}
\label{sec:intro}

Consider an embodied agent asked to ``prepare a hotel room for the next guest.''
The request specifies the desired outcome rather than an itemized checklist of objects, rules, or steps.
Used cups and damp towels become actionable targets only after the agent inspects the room, locates clean replacements, and infers placement rules from scene cues; each subsequent observation verifies action effects or exposes errors requiring replanning.
Translating underspecified goals into closed-loop 3D behavior centers on \textbf{autonomous decision-making} across perception, active information gathering, planning, and memory.

Isolating these capabilities remains difficult because embodied outcomes couple cognitive reasoning with physical control.
Static-plan evaluation removes motor errors yet discards closed-loop visual feedback~\citep{eai}.
Conversely, continuous low-level control couples reasoning with grasp precision and balance, letting motor slips derail sound plans~\citep{behavior1k,embodiedbench}.
Discrete 3D benchmarks avoid motor bottlenecks via named action vocabularies~\citep{alfred,habitat2,embodiedbench,longact}, yet explicit skill names (\eg, \textit{Slice}, \textit{pick up the towel}) leak available operations and targets in text.
Meanwhile, ARC-AGI-3~\citep{arcagi3} evaluates rule discovery and efficiency without instructions, but in synthetic 2D grids divorced from language goals, 3D occlusion, and everyday utility.
Situating interactive rule discovery, implicit-goal resolution, and emergency adaptation inside realistic everyday environments directly tests practical capabilities required for human-assisting embodied agents.

We introduce \textbf{ARC-AGI-3D}, spanning 12 everyday 3D scenes across five domains (Figure~\ref{fig:pic1}), organized along two complementary axes: \textbf{two levels of instruction abstraction} and \textbf{two levels of robot control}.
On the instruction axis, each scene defines four independently solvable tasks progressing from direct execution (L1) to scene-specific rules (L2), longer coupled workflows demanding spatial memory (L3)~\citep{longact}, and timed mid-task emergencies (L4)~\citep{tarsphere}.
All 48 tasks pair \emph{standard} and \emph{abstract} descriptions under identical starts and predicates, yielding 96 variants whose abstract prompts omit $66.49\%$ of reference semantic slots on average (Eq.~\eqref{eq:semantic_implicitness}).

On the control axis, ARC-AGI-3D offers two complementary tracks over the same 48 task families.
The \textbf{High-Level} track lets humans and generalist agents control a simulated Unitree G1 in MuJoCo via keyboard-equivalent navigation, first- and switchable third-person cameras, and a generic pose-conditioned \texttt{interact} command under a finite energy budget, isolating cognitive decision-making.
The \textbf{Native} track defines a standardized open physical interface---exposing timed base velocities, joint and gripper targets, multi-camera views, and proprioception across five simulated robots---under contact-rich rigid/deformable physics and post-release stability checks for embodied robotic agents.

In this paper, all human and multimodal agent benchmarks are conducted on the High-Level track across both instruction abstraction levels, comparing 20 first-attempt external volunteers with ten model--harness configurations: six base multimodal models in a minimal stateless harness (H0), CLI agents (Claude Code~\citep{anthropic2025claudecode} with Opus~5.5; Codex CLI~\citep{openai2025codexcli} with GPT-6 Astra), and specialized harnesses (VISTA~\citep{han2026vista}; Continual Harness~\citep{karten2026continual} on Astra).
For the Native track, we specify its open control interface across five simulated robots and confirm 48/48 fixed-start task solvability, stability gating, and deformable-mesh soundness on Quanta X1 Pro/G (Section~\ref{sec:native_track}; Appendix~\ref{sec:native}).
Because existing end-to-end visuomotor models do not yet cover the combined multi-room mobile manipulation, multi-camera inspection, deformable handling, and long-horizon reasoning required across all 48 tasks, autonomous observation-only robotic evaluation is released as an open community track.

\Needspace{11\baselineskip}
\smallskip
\noindent\textbf{Contributions.}
\begin{enumerate}[leftmargin=1.2em, itemsep=1pt, topsep=1pt]
    \item \textbf{Dual-axis 3D benchmark (two instruction levels $\times$ two control levels).} Across 12 everyday scenes and 48 task families (L1--L4), we pair Standard/Abstract prompts (66.49\% mean implicitness) with a fully evaluated High-Level track and a standardized, solvability-verified Native open track supporting five robot embodiments.
    \item \textbf{Instruction abstraction and interactive recovery.} Under matched starts and predicates, we show that abstract goals sharply reduce initial workflow coverage and that while closed-loop visual exploration narrows this gap, stronger agents and humans still exhibit measurable execution loss.
    \item \textbf{Multi-family High-Level evaluation.} Across ten configurations (120 scored trials each) and 960 human trials, the top agent reaches 45.8\% independent success vs.\ 88.1\% for humans, cross-task transfer varies across memory designs, and L4 emergencies remain largely unsolved (4/240).
\end{enumerate}

\section{Related Work}
\label{sec:related_work}

Table~\ref{tab:benchmark_comparison} compares ARC-AGI-3D with representative interactive reasoning and 3D embodied benchmarks.

\begin{table}[htbp]
\begingroup
\DeclareRobustCommand{\cmark}{\textcolor[HTML]{008800}{\ding{52}}}
\DeclareRobustCommand{\pmark}{\textcolor[HTML]{D97706}{$\bigcirc$}}
\DeclareRobustCommand{\nmark}{\textcolor[HTML]{CC0000}{\ding{55}}}
\providecommand{\makecell}[1]{\begin{tabular}[c]{@{}c@{}}#1\end{tabular}}
\centering
\captionsetup{font=small,skip=3pt}
\caption{
\textbf{Interactive reasoning and 3D embodied benchmarks.}
\cmark: full benchmark support; \pmark: partial or restricted support (\eg, non-paired splits, tabletop multi-view, or subset human trials); \nmark: not supported or not reported.
Criteria cover synchronized egocentric/third-person views, instance-wise paired explicit/abstract goals,
finding and applying task rules under explicit action or energy budgets, unexpected runtime events requiring online response,
controlled cross-task experience transfer, and same-interface first-attempt human gameplay.
ARC-AGI-3D is shown as a unified dual-track suite covering both High-Level and Native control interfaces.
}
\label{tab:benchmark_comparison}
\scriptsize
\setlength{\tabcolsep}{3pt}
\renewcommand{\arraystretch}{1.12}
\setlength{\aboverulesep}{1.2pt}
\setlength{\belowrulesep}{1.8pt}
\begin{tabularx}{\textwidth}{@{}>{\raggedright\arraybackslash}p{0.255\textwidth}>{\raggedright\arraybackslash}p{0.175\textwidth}>{\raggedright\arraybackslash}Xcccccc@{}}
\toprule
\textbf{Benchmark}
& \textbf{Setting \& Views}
& \textbf{Action Space}
& \makecell{\textbf{Dual}\\\textbf{View}}
& \makecell{\textbf{Paired}\\\textbf{Abst.}}
& \makecell{\textbf{Rule \&}\\\textbf{Budget}}
& \makecell{\textbf{Mid-Task}\\\textbf{Event}}
& \makecell{\textbf{Cross-}\\\textbf{Task}}
& \makecell{\textbf{Human}\\\textbf{1st-Try}}
\\
\midrule
ARC-AGI-3~\citep{arcagi3}
    & 2D grid; top-down
    & Keys / grid click
    & \nmark
    & \nmark
    & \cmark
    & \nmark
    & \pmark
    & \cmark
\\
ALFRED~\citep{alfred}
    & 3D homes; ego
    & Named skills + mask
    & \nmark
    & \pmark
    & \nmark
    & \nmark
    & \nmark
    & \pmark
\\
BEHAVIOR-1K~\citep{behavior1k}
    & 3D multi-scene; ego
    & Continuous motor
    & \nmark
    & \nmark
    & \nmark
    & \nmark
    & \nmark
    & \pmark
\\
PARTNR~\citep{partnr}
    & 3D homes; ego
    & Named skills (multi-agent)
    & \nmark
    & \nmark
    & \nmark
    & \nmark
    & \nmark
    & \pmark
\\
VLABench~\citep{vlabench}
    & 3D tabletop; multi-cam
    & 7-DoF / skills
    & \pmark
    & \pmark
    & \nmark
    & \nmark
    & \nmark
    & \nmark
\\
HAZARD~\citep{hazard}
    & 3D disaster; ego
    & Navigation / reach
    & \nmark
    & \nmark
    & \nmark
    & \pmark
    & \nmark
    & \nmark
\\
EmbodiedBench~\citep{embodiedbench}
    & 3D suites; ego
    & Named skills / 7-DoF
    & \pmark
    & \pmark
    & \nmark
    & \nmark
    & \nmark
    & \nmark
\\
EmbodiedEval~\citep{embodiedeval}
    & 3D multi-scene; ego
    & Named action options
    & \nmark
    & \nmark
    & \nmark
    & \nmark
    & \nmark
    & \cmark
\\
IntentionNav~\citep{intentionnav}
    & 3D homes; ego
    & Navigation waypoints
    & \nmark
    & \cmark
    & \nmark
    & \nmark
    & \nmark
    & \nmark
\\
LongAct~\citep{longact}
    & 3D homes; ego
    & Named manipulation
    & \nmark
    & \pmark
    & \nmark
    & \nmark
    & \pmark
    & \pmark
\\
HumanCLAW~\citep{humanclaw}
    & 3D homes; ego
    & Atomic body skills
    & \nmark
    & \nmark
    & \nmark
    & \nmark
    & \nmark
    & \nmark
\\
TARSphere~\citep{tarsphere}
    & 3D services; ego+LiDAR
    & Multi-level skills
    & \nmark
    & \pmark
    & \nmark
    & \cmark
    & \nmark
    & \nmark
\\
\midrule
\rowcolor{gray!12}
\textbf{ARC-AGI-3D (Ours)}
    & \textbf{3D 5 domains; ego+3PV / multi-cam}
    & \textbf{High-Level \& Native (full robot API)}
    & \textbf{\cmark}
    & \textbf{\cmark}
    & \textbf{\cmark}
    & \textbf{\cmark}
    & \textbf{\cmark}
    & \textbf{\cmark}
\\
\bottomrule
\end{tabularx}
\endgroup
\end{table}

\paragraph{Embodied task benchmarks and interfaces.}
Interactive 3D suites range from household instruction following in ALFRED~\citep{alfred} to physical rearrangement and multi-agent tasks in Habitat~2.0~\citep{habitat2}, BEHAVIOR-1K~\citep{behavior1k}, and PARTNR~\citep{partnr}.
Embodied Agent Interface~\citep{eai} isolates symbolic planning without visual execution, whereas EmbodiedBench~\citep{embodiedbench} and EmbodiedEval~\citep{embodiedeval} evaluate multimodal navigation, manipulation, and QA.
HumanCLAW~\citep{humanclaw} avoids balance and motor errors via atomic body skills but focuses on egocentric search and sitting.
CHAI~\citep{chai} uses pixel-parameterized \texttt{INTERACT(x,y)}, whereas most discrete suites expose named skill menus (\eg, \textit{Slice}, \textit{wash}) that leak affordances in text and use narrow egocentric views, despite bottlenecks in active exploration~\citep{openeqa} and multi-view fusion~\citep{lee2025integrating}.
ARC-AGI-3D pairs a High-Level track (dual views plus pose-conditioned \texttt{interact}) with a Native track exposing base, joint, and gripper control under contact-rich physics.

\paragraph{Instruction specificity and implicit intent.}
\citet{chai} predict visual goals before generating actions, and VLABench~\citep{vlabench} brings implicit intent and world knowledge to tabletop manipulation.
IntentionNav~\citep{intentionnav} varies implicit cues across matched targets but ends at single-object navigation, whereas LongAct~\citep{longact} evaluates thousand-step household routines across detailed and concise splits using ground-truth segmentation and named primitives.
Rather than comparing separate splits or navigation-only targets, we pair all 48 multi-step tasks with standard and abstract descriptions under identical states and predicates, quantifying semantic implicitness to evaluate both initial goal interpretation and interactive recovery.

\paragraph{Interactive rule discovery and dynamic adaptation.}
ARC~\citep{chollet2019measure} formulated intelligence around skill-acquisition efficiency on unfamiliar tasks, inspiring latent causal discovery in Alchemy~\citep{alchemy}, game-based reasoning in SmartPlay~\citep{smartplay}, and interactive 2D grid games calibrated against first-attempt human efficiency in ARC-AGI-3~\citep{arcagi3}.
In 3D environments, HAZARD~\citep{hazard} studies object rescue under spreading fire, flood, or wind that agents cannot resolve, while TARSphere~\citep{tarsphere} introduces event-driven disruptions, task updates, and NPC coordination.
ARC-AGI-3D brings interaction-driven rule discovery and explicit energy budgets to language-conditioned everyday 3D tasks---bridging interactive reasoning with grounded scenarios relevant to real-world assistance---and adds timed L4 emergencies that agents must detect, prioritize, and resolve (or prevent) while preserving main-task progress.

\paragraph{Long-horizon memory and experience reuse.}
Prior benchmarks evaluate within-episode spatial recall in maze navigation~\citep{memorymaze} and embodied question answering~\citep{openeqa}, whereas agent frameworks accumulate cross-trial non-parametric memory via verbal reflection~\citep{reflexion}, insight extraction~\citep{expel}, or skill libraries~\citep{voyager}.
Because most 3D suites evaluate episodes independently, ARC-AGI-3D pairs standalone L3 evaluation with a controlled L2-to-L3 transfer protocol under energy budgets to test whether prior scene experience reduces action and energy costs.

\section{ARC-AGI-3D Benchmark}
\label{sec:formatting}

\begin{figure}[t]
    \centering
    \includegraphics[width=\linewidth]{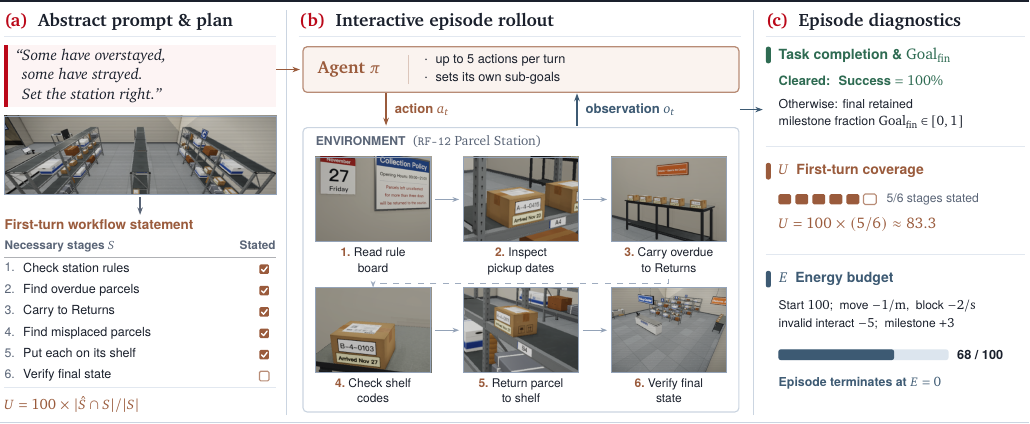}
    \par\vspace{2pt}
    {\footnotesize\setlength{\tabcolsep}{4pt}
    \begin{tabularx}{\linewidth}{@{}l>{\raggedright\arraybackslash}p{.255\linewidth}>{\raggedright\arraybackslash}p{.245\linewidth}>{\raggedright\arraybackslash}X@{}}
    \toprule
    \textbf{Control track} & \textbf{Observation space} & \textbf{Action interface} & \textbf{Example: library reshelving}\\
    \midrule
    High-Level & Head view, switchable third-person camera, HUD & Discrete navigation and a generic \texttt{interact} command & Position and orient the robot; invoke \texttt{interact} to pick up or shelve the book.\\[2pt]
    Native & On-demand multi-camera views, task cues, and proprioception & Timed base velocities, joint targets, and gripper commands & Approach, close the gripper, carry and align the book, then release and withdraw.\\
    \bottomrule
    \end{tabularx}}
    \caption{\textbf{Dual-track execution pipeline in ARC-AGI-3D.} Top: High-Level parcel-station workflow and episode diagnostics (task completion/milestone progress, workflow coverage $U$, and energy budget $E$). Bottom: comparison of High-Level and Native control tracks on library reshelving.}
    \label{fig:pic2}
\end{figure}


\subsection{Task Design and Instruction Abstraction}

ARC-AGI-3D comprises 48 tasks across 12 scenes in five domains (Figure~\ref{fig:pic1}; Appendix~\ref{sec:suppl_environments}).
Each scene defines four independently solvable levels: \textbf{L1} tests direct execution, \textbf{L2} requires inspection to uncover scene-specific rules, \textbf{L3} extends L2 into longer workflows requiring planning and memory, and \textbf{L4} injects a timed emergency into L2.
Every task pairs a \emph{standard} and an \emph{abstract} instruction under identical initial states and predicates, yielding 96 variants.

\paragraph{Two levels of instruction abstraction.}
Motivated by predicate--argument structure~\citep{palmer2005proposition} and rate--distortion trade-offs~\citep{mit2016ratedistortion}, we decompose instruction detail into semantic slots covering actions, objects, destinations, quantities, states, and rules.
For pair $i$, let $N_i$ count slots explicitly stated in the standard prompt and $N_i^{\mathrm{abs}}$ those retained (or equivalently paraphrased) in the abstract prompt.
Setting $D_i^{\mathrm{std}}=100$ as the pairwise reference and weighting slots equally defines the \emph{semantic-detail implicitness rate} and \emph{abstract explicitness} for $N_i>0$:
\begin{equation}
    \Delta A_i = 100\,\frac{N_i-N_i^{\mathrm{abs}}}{N_i},
    \qquad
    D_i^{\mathrm{abs}} = 100\,\frac{N_i^{\mathrm{abs}}}{N_i}.
    \label{eq:semantic_implicitness}
\end{equation}
Human annotation across all 48 pairs (Appendix~\ref{sec:suppl_abstraction_math}) yields a mean implicitness rate of $66.49\%$.
Here $D_i^{\mathrm{std}}=100$ serves as the pairwise reference quantifying relative detail omission between matched prompts.

\paragraph{Task difficulty.}
Across L1--L4, tasks systematically scale along five practical axes: \emph{execution load} (required interactions and travel distance), \emph{information acquisition} (scene cues and inspection effort), \emph{goal implicitness} (unstated prerequisites and deductions beyond $\Delta A_i$), \emph{dependency coupling} (ordering constraints and prerequisites), and \emph{rule novelty} (scene-specific conventions).

\subsection{Two Control Levels: High-Level and Native}
\label{sec:agents}
\label{sec:native_track}

\paragraph{High-Level control track.}
Built for generalist decision agents and human gameplay, the High-Level track controls a simulated Unitree G1 via keyboard-equivalent actions and a pose-conditioned \texttt{interact} command with no object ID.
Each step returns two RGB views (head camera plus switchable third-person camera) with HUD overlays (Figure~\ref{fig:pic2}).
Actions cover moving ($0.05$--$2$\,m), turning, head pitch, camera switching, waiting ($1$--$15$\,s), and \texttt{interact}.
In library reshelving (\texttt{RF-02-L2}), invoking \texttt{interact} near a book resolves the nearest eligible target and executes pickup kinematics, while a second call at a shelf requests placement (wrong shelf colors incur $-5$ energy).
Humans issue one action per turn; agents submit up to five per decision, halted early by blocking, interaction feedback, or energy changes. Task clocks pause during deliberation while physics continues; caps are 150 decisions, $1{,}800$\,s game time, and $14{,}400$\,s wall time.

\paragraph{Native control track.}
Built for end-to-end embodied robotic agents, the Native track exposes full sensing and actuation interfaces across five simulated robots (Unitree G1 with Dex3 hands, AlohaMini2, Quanta X1 Pro/G, X2 Lite, and X2 Pro; Appendix~\ref{sec:suppl_physics}).
Controllers submit timed blocks of 1--64 frames (20--200\,ms spacing) with base velocities, joint or end-effector targets, and gripper commands, querying multi-camera views, task cues, and proprioception on demand.
MuJoCo~4.1.0 simulates rigid and deformable contact, while state machines track appliances and events.
Returning a book requires direct approach, grasp, transport, upright alignment ($\le 15^\circ$), release, and withdrawal; the Native evaluator additionally checks physical support, settling, and full contact termination, and agents must confirm manipulation from wrist views and finger proprioception rather than command acknowledgement alone.
Both tracks share the same 12 scenes, 48 task specifications, and paired standard/abstract instructions, while adapting low-level object representations (\eg, pre-rolled deformable garments) and contact-level completion predicates where physical actuation requires it.

\subsection{Evaluation, Energy Budget, and Validation}
The primary score is deterministic task completion before termination, complemented by final milestone progress ($\mathrm{Goal}_{\mathrm{fin}}$), workflow coverage ($U$), and energy accounting ($E$; Figure~\ref{fig:pic2}).
On the High-Level track, energy starts at 100 units: billed travel costs 1\,unit/m, sustained blocking drains 2\,units/s, invalid \texttt{interact} calls deduct 5\,units, and first-time milestones restore up to 3\,units (capped at 100); zero energy fails the episode (Appendix~\ref{sec:suppl_energy_attrition}).

\paragraph{Construction and dual-track validation.}
High-Level tasks undergo declarative specification, seeded instantiation (supporting held-out private evaluation seeds beyond the public seed-42 split to curb layout memorization), reference-trajectory checks, and release review by two designers and two testers (each solving every task within two attempts).
On the Native track, we confirm 48/48 fixed-start physical solvability and evaluator soundness via privileged-state planning and open-loop 50\,Hz native replay on Quanta X1 Pro/G (seed 42; Appendix~\ref{sec:native}): all 48/48 pass task and post-stop checks, 48/48 negative controls (360 steps) yield zero false positives, post-release stability gates catch premature logic proposals on 31/44 rigid-body routes (median delay 0.22\,s), and tetrahedral volume checks ($J_t > 0$) eliminate silent garment inversions in laundry (14/16 $\rightarrow$ 0/16). Because current end-to-end visuomotor policies do not yet span all 48 multi-room mobile-manipulation tasks, autonomous observation-only evaluation on the Native track is established as an open community track.

\section{Experiments}
\label{sec:experiments}

\subsection{Experimental Setup}
\label{sec:exp_setup}
We evaluate ten model--harness configurations across three families alongside a human reference on the High-Level track, spanning both instruction levels (for the Native track, where current end-to-end visuomotor models do not yet span all 48 multi-room tasks, Section~\ref{sec:native_track} and Appendix~\ref{sec:native} provide the open interface and physical solvability verification).
Each configuration executes 96 independent episodes (48 tasks $\times$ 2 instruction conditions) and 24 continuous L2-to-L3 transfer chains scored on target L3, yielding 120 scored trials (Table~\ref{tab:overall_success}).
Given the API and compute cost of 1,200 full-episode multimodal runs, we evaluate one scored run per variant on seed 42 (retaining model/task failures while replacing infrastructure interruptions) and compare complete agent configurations under their native budgets.

\textbf{Base Multimodal Models.}
We evaluate six models without external tools or persistent chat state under our minimal stateless harness (H0; Section~\ref{sec:agents}; current views, $\le 1{,}500$-character note, last 40 steps):
Claude Opus~5.5~\citep{anthropic2026claudeopus55}, GPT-6 Astra~\citep{openai2026gpt6astra}, Claude Fable~5.1~\citep{anthropic2026claudefable51}, DeepSeek V4.1-Flash~\citep{deepseekai2026deepseekv41flash}, Qwen3.5-27B~\citep{qwen2026qwen35}, and Qwen3.6-27B~\citep{qwen2026qwen36}.

\textbf{Generalist CLI Agents.}
We connect two MCP CLI agents inside network-isolated containers: Claude Code~\citep{anthropic2025claudecode} with Opus~5.5 and Codex CLI~\citep{openai2025codexcli} with GPT-6 Astra.

\textbf{Visual and Self-Improving Harnesses.}
Fixing GPT-6 Astra, we test VISTA~\citep{han2026vista} (structured visual memory) and Continual Harness~\citep{karten2026continual} (online skill and subagent adaptation). Prompts and model settings appear in Appendix~\ref{sec:suppl_prompts}.

\textbf{Human Reference.}
Twenty external volunteers recruited outside the research team (between-subjects: 10 standard, 10 abstract) completed all 48 tasks in their assigned set under the shared dual-view interface and 100-unit energy budget, issuing one action per turn. Tasks were administered in randomized order over one week in self-paced sessions to avoid fatigue, scoring each participant's first completed attempt per task. Because each level within a scene introduces distinct goals, rules, object states, or timed emergencies, scene familiarity across levels has limited impact on task completion (Appendix~\ref{sec:suppl_human_baseline}).

\subsection{Main Results}
\label{sec:exp_overall}
Completing tasks in ARC-AGI-3D remains challenging for all automated systems (Table~\ref{tab:overall_success}).
Across the 96 independent variants, human participants achieve an $88.1\%$ first-attempt success rate ($846/960$), whereas the strongest automated configuration, VISTA with Astra, completes $44/96$ ($45.8\%$; $56/120$ or $46.7\%$ including 24 transfer targets), leaving $52$ independent tasks unfinished.
Agent scaffolding substantially improves execution over stateless prompting: on GPT-6 Astra, VISTA ($45.8\%$), Codex CLI ($39/96$, $40.6\%$), and Continual Harness ($23/96$, $24.0\%$) outperform H0 ($17/96$, $17.7\%$) by $28.1$, $22.9$, and $6.3$ percentage points (pp), respectively; similarly, Claude Code raises Opus~5.5 from $10/96$ ($10.4\%$) to $24/96$ ($25.0\%$).
Because configurations pair distinct prompts, tools, memory structures, and inference budgets (\eg, VISTA uses $\approx 4.3\times$ more tokens per episode than H0 Astra; Appendices~\ref{sec:suppl_harness_cost}--\ref{sec:suppl_prompts}), these results reflect end-to-end system performance.
Among the remaining base models under H0, Fable~5.1 completes $15/96$ ($15.6\%$), DeepSeek V4.1-Flash $3/96$ ($3.1\%$), Qwen3.5-27B $1/96$ ($1.0\%$), and Qwen3.6-27B none.
Performance also drops sharply with difficulty, reaching at most $8/24$ ($33.3\%$) on independent L3 workflows and $1/24$ ($4.2\%$) on L4 emergency tasks. Scene breakdowns, 3D trajectories, failure modes, and token costs appear in Appendices~\ref{sec:suppl_human_model_empirical}--\ref{sec:suppl_error_taxonomy} and~\ref{sec:suppl_harness_cost}.

\begin{table}[htbp]
  \centering
  \scriptsize
  \captionsetup{font=small,skip=3pt}
  \caption{\textbf{Task completion on the High-Level track.} L1--L4 and the Standard (\textbf{Std.}) / Abstract (\textbf{Abs.}) splits each sum to the 96-variant independent score (\textbf{Indep.}). \textbf{Overall} adds 24 continuous L2$\rightarrow$L3 transfer targets evaluated on L3 regardless of L2 outcome. Human trials cover independent tasks only.}
  \label{tab:overall_success}
  \setlength{\tabcolsep}{2.2pt}
  \renewcommand{\arraystretch}{1.06}
  \setlength{\aboverulesep}{1pt}
  \setlength{\belowrulesep}{1.5pt}
  \begin{tabular*}{\textwidth}{@{\extracolsep{\fill}}lrrrrrrrrr@{}}
    \toprule
    Model & L1 & L2 & L3 & L4 & Std. & Abs. & Indep. & L2$\rightarrow$L3 & Overall \\
    \midrule
    DeepSeek & 1/24 & 2/24 & 0/24 & 0/24 & 2/48 & 1/48 & 3/96 (3.1\%) & 0/24
      & 3/120 (2.5\%) \\
    Astra & 8/24 & 6/24 & 3/24 & 0/24 & 9/48 & 8/48 & 17/96 (17.7\%) & 3/24
      & 20/120 (16.7\%) \\
    Fable & 10/24 & 3/24 & 1/24 & 1/24 & 7/48 & 8/48 & 15/96 (15.6\%) & 1/24
      & 16/120 (13.3\%) \\
    Opus & 5/24 & 4/24 & 1/24 & 0/24 & 5/48 & 5/48 & 10/96 (10.4\%) & 0/24
      & 10/120 (8.3\%) \\
    Qwen3.5 & 1/24 & 0/24 & 0/24 & 0/24 & 0/48 & 1/48 & 1/96 (1.0\%) & 0/24
      & 1/120 (0.8\%) \\
    Qwen3.6 & 0/24 & 0/24 & 0/24 & 0/24 & 0/48 & 0/48 & 0/96 (0.0\%) & 0/24
      & 0/120 (0.0\%) \\
    \midrule
    Codex (Astra) & 16/24 & 16/24 & 6/24 & 1/24 & 21/48 & 18/48 & 39/96 (40.6\%) & 7/24
      & 46/120 (38.3\%) \\
    Claude Code (Opus) & 11/24 & 10/24 & 3/24 & 0/24 & 12/48 & 12/48 & 24/96 (25.0\%) & 6/24
      & 30/120 (25.0\%) \\
    \midrule
    VISTA & 19/24 & 16/24 & 8/24 & 1/24 & 25/48 & 19/48 & \textbf{44/96 (45.8\%)} & 12/24
      & 56/120 (46.7\%) \\
    Continual Harness & 11/24 & 7/24 & 4/24 & 1/24 & 14/48 & 9/48 & 23/96 (24.0\%) & 1/24
      & 24/120 (20.0\%) \\
    \midrule
    Humans ($N{=}20$) & 231/240 & 220/240 & 203/240 & 192/240 & 438/480 & 408/480 & 846/960 (88.1\%) & --- & --- \\
    \bottomrule
  \end{tabular*}
\end{table}

\subsection{Effect of Instruction Abstraction on Performance}
\label{sec:exp_descriptions}

\begin{figure}[t]
    \centering
    \includegraphics[width=\linewidth]{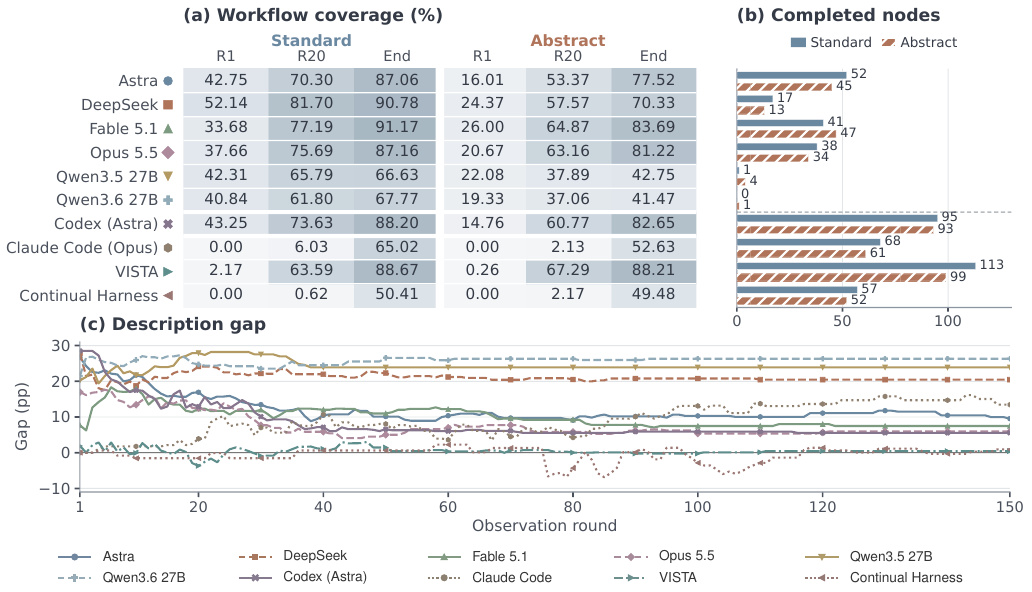}
    \caption{\textbf{Effect of instruction abstraction on workflow coverage and goal completion.} (a) Cumulative proportion of 193 reference workflow stages stated in the main agent's public text by observation 1 (R1), round 20 (R20), and episode end, averaged over 452 eligible standard--abstract pairs. (b) Initially unmet goal nodes satisfied at termination out of 176 per condition across all 480 pairs. (c) Standard minus abstract coverage gap (pp) over 150 observation rounds, carrying final values forward after termination.}
    \label{fig:pic3}
\end{figure}

\paragraph{Initial workflow coverage and goal completion.}
Figure~\ref{fig:pic3}(a,b) compares workflow stages articulated in public agent outputs at round~1 (R1; averaged over the 452/480 pairs where both runs state at least one task-specific step in public text) against goal nodes physically satisfied at termination (all 480 pairs).
Because evaluated agent harnesses expose heterogeneous internal traces---ranging from stateless JSON outputs to closed CLI subagents and external scratchpads---coverage is measured uniformly on the main agent's public text and analyzed alongside physical node and whole-task completion.
Among base models under H0, DeepSeek reaches the highest R1 coverage on standard prompts ($52.14\%$), but abstract prompts cut its initial coverage by $27.78$\,pp; Astra and Opus~5.5 show similar initial drops of $26.74$ and $16.99$\,pp.
Early workflow verbalization, however, diverges from physical execution across harnesses: Codex CLI and H0 on Astra start with similar R1 coverage, yet Codex CLI completes far more goal nodes ($95/93$ vs.\ $52/45$ under standard/abstract prompts), while VISTA begins with minimal public R1 verbalization ($2.17\%/0.26\%$) yet attains the highest physical node completion ($113/99$).

\paragraph{Interactive recovery and whole-task impact.}
Figure~\ref{fig:pic3}(a,c) tracks how agents recover missing task details through subsequent visual interaction.
Among H0 base models, Astra and Opus~5.5 narrow their standard--abstract coverage gaps to $9.54$ and $5.94$\,pp by episode end, whereas DeepSeek retains a $20.44$\,pp gap, and Fable~5.1 reaches the highest final abstract coverage in this group ($83.69\%$) despite modest R1 coverage.
Across Astra harnesses, Codex CLI surpasses H0 in final abstract coverage ($82.65\%$ vs.\ $77.52\%$), while VISTA rises rapidly to $63.59\%/67.29\%$ by R20 and $88.67\%/88.21\%$ by episode end; Continual Harness remains lower in both conditions ($50.41\%$ vs.\ $49.48\%$, contributing $23/48$ eligible pairs).
This closed-loop recovery is directly mirrored in whole-task completion (Table~\ref{tab:overall_success}): as agents explore the environment and uncover concrete subgoals, the initial abstraction penalty shrinks substantially.
For stateless base models (H0), low overall completion combined with exploration recovery leaves aggregate success flat across conditions ($23/288$ Standard vs.\ $23/288$ Abstract; Claude Code likewise achieves $12/48$ on both).
By contrast, for stronger scaffolded agents capable of executing multi-step workflows, abstract prompts still incur consistent execution loss---VISTA drops from $25/48$ to $19/48$ (and from $113$ to $99$ completed nodes), Continual Harness from $14/48$ to $9/48$, and Codex CLI from $21/48$ to $18/48$, paralleling the human gap ($91.3\%$ vs.\ $85.0\%$).
Thus, visual exploration substantially mitigates the initial abstraction bottleneck but does not eliminate execution loss in capable agents.

\Needspace{7\baselineskip}
\subsection{Active Observation Across Harnesses}
\label{sec:active_observation_harnesses}

Because expressing task details in text does not guarantee physical completion, we conduct a controlled fixed-backbone study on GPT-6 Astra to examine how different harnesses gather visual information and transition to action.
We count successful camera-only switches as a share of all environment decisions (including rejected requests, excluding R1) across H0, Codex CLI, VISTA, and Continual Harness.

\begin{figure}[htbp]
    \centering
    \includegraphics[width=0.96\linewidth]{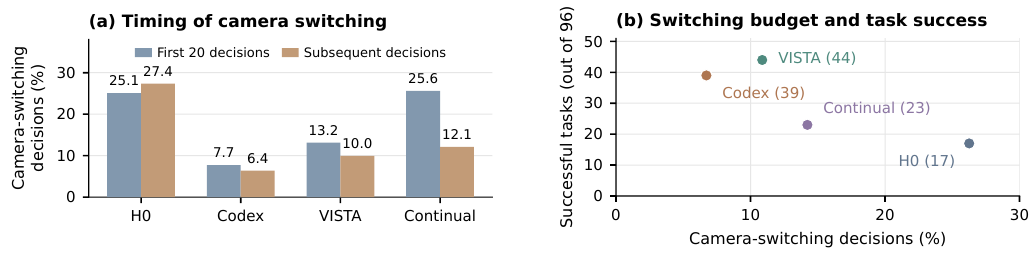}
    \caption{\textbf{Camera-switching budgets and task success across Astra harnesses.}
    (a) Camera-switching share in the first 20 and subsequent decisions on 79 tasks common to all four harnesses.
    (b) Whole-episode switching share versus completed tasks across the 96 independent tasks.}
    \label{fig:active_observation_budgets}
\end{figure}

Figure~\ref{fig:active_observation_budgets}(a) reveals distinct observation schedules on the 79 tasks where all four harnesses reach 20 decisions.
Without persistent visual memory, H0 relies on repeated forward camera cycling---devoting $25.06\%$ of its first 20 decisions and $27.36\%$ thereafter to camera switches.
Continual Harness front-loads scene surveying instead, lowering its switching share from $25.63\%$ to $12.09\%$ after the initial 20 decisions.

Figure~\ref{fig:active_observation_budgets}(b) compares whole-episode switching share against task completion across the 96 independent variants on the Astra backbone.
Codex CLI and VISTA spend only $6.72\%$ and $10.87\%$ of decisions switching cameras yet complete $39$ and $44$ tasks, whereas Continual Harness ($14.23\%$) and stateless H0 ($26.26\%$) complete $23$ and $17$ tasks.
Retaining multi-view context across turns reduces redundant camera cycling and frees decision steps for physical execution.

\begin{figure}[t]
    \centering
    \includegraphics[width=0.84\linewidth]{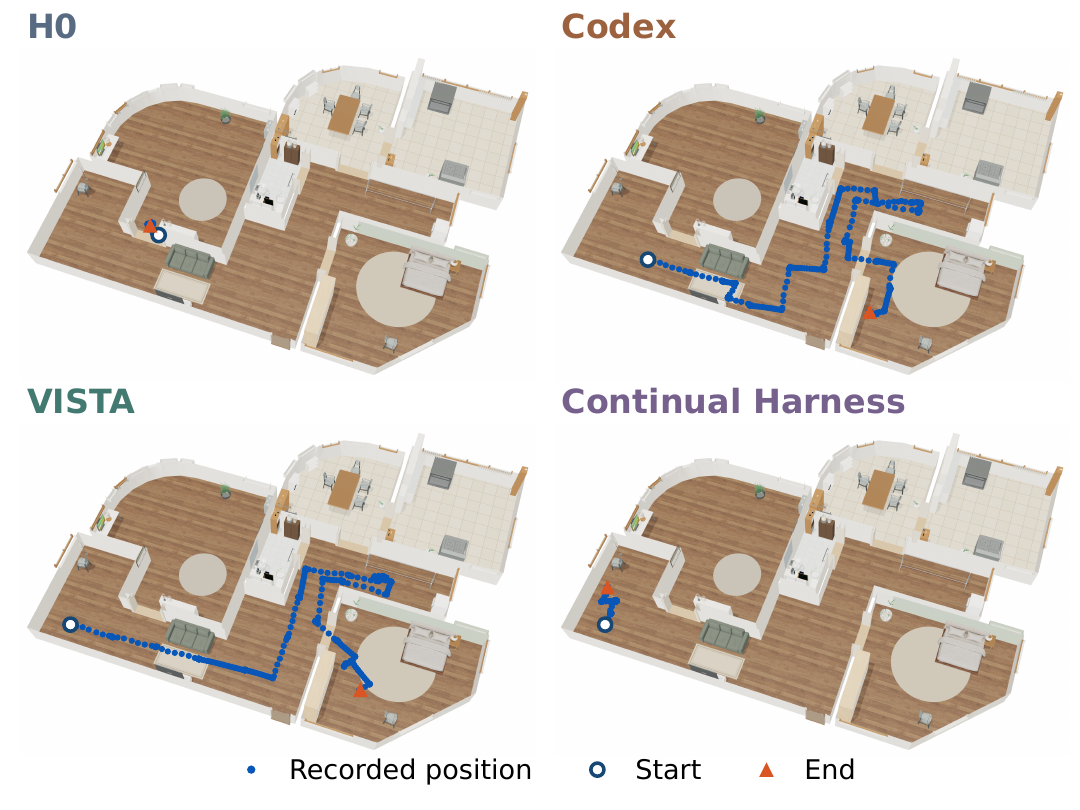}
    \caption{\textbf{Robot trajectories following camera browsing.}
    Each panel shows the next 20 environment decisions in Standard \texttt{RF-03-L3} using GPT-6 Astra with a different harness.
    Blue dots mark recorded positions nearest to $0.5$\,s game-time intervals; circles and triangles denote start and end positions.}
    \label{fig:post_camera_trajectories}
\end{figure}

Figure~\ref{fig:post_camera_trajectories} illustrates movement over the next 20 decisions after camera browsing in Standard \texttt{RF-03-L3}.
H0 and Continual Harness remain confined near the starting region, whereas Codex CLI and VISTA traverse the living room, hallway, and laundry area into the bedroom (though VISTA still fails the full task).
Together, these results highlight two requirements for effective active perception: deciding when sufficient visual information has been gathered, and translating multi-view observations into localization, route selection, and action verification.

\Needspace{7\baselineskip}
\subsection{Effect of Prior Scene Experience}
\label{sec:exp_transfer}

Because L2 itself is challenging across models and full L3 completion remains low for several configurations, our L2-to-L3 protocol tests general prior-experience transfer: whatever layout, object, and rule knowledge an agent acquires during L2 carries over into L3 regardless of L2 completion, after resetting the physical L3 scene and energy budget.
Holding model, scene, instruction condition, and seed fixed, we report both whole-task transfer gains/losses across all 24 paired L3 targets and shared-node cost savings.
Across the transition, H0 passes only the final L2 note into a fresh conversation, CLI agents retain dialogue and workspace files, VISTA preserves visual memory, and Continual Harness retains adapted skills and subagents.

Restricting each pair to initially unmet goal nodes attained in both runs, $K$ counts dispatched moves, turns, and interactions (including failed attempts; excluding camera switches, head tilts, waits, and skipped actions), and $E$ sums travel, blocking, and error charges before rewards from L3 start to first attainment.
Averaging $K$ and $E$ over shared nodes per task and then equally across tasks with at least one shared node yields $\bar K$ and $\bar E$, with action and energy saving rates $G_K$ and $G_E$:
\begin{equation}
  G_X = 100\!\left(1-\frac{\bar X^{\mathrm{cont}}}{\bar X^{\mathrm{ind}}}\right),\qquad X\in\{K,E\}.
  \label{eq:exp_action_saving}
\end{equation}
Table~\ref{tab:exp_transfer} reports paired gains/losses, shared-node sample sizes, and cost savings.
Under notes-only H0 transfer, savings are inconsistent or negative: Astra reduces actions by $3.88\%$ ($G_E = -0.56\%$, $+1/-1$ turnover), Opus~5.5 saves $18.70\%$ energy with $5.88\%$ more actions ($0/-1$), and Fable~5.1 ($-1.57\%$, $-0.30\%$) and DeepSeek ($-54.39\%$, $-38.90\%$, based on a single shared node) incur higher costs.
Only VISTA and the two CLI agents achieve positive savings on both metrics: VISTA saves $17.21\%$ of actions and $17.75\%$ of energy across 71 shared nodes (20 pairs) while gaining four completions and losing none ($8/24 \rightarrow 12/24$), Codex CLI saves $9.89\%$ and $7.83\%$ ($+2/-1$), and Claude Code saves $3.65\%$ and $13.81\%$ ($+3/0$).
Continual Harness exhibits negative transfer ($-4.18\%$ actions, $-5.15\%$ energy), matching its L3 completion drop from $4/24$ to $1/24$ (Appendix~\ref{sec:suppl_experience_transfer}).

\begin{table}[htbp]
  \centering
  \small
  \captionsetup{font=small,skip=4pt}
  
  \caption{\textbf{Paired L3 outcomes.} Gains/losses count targets completed only after L2 or only independently (24 pairs). Pairs/nodes gives the sample for action and energy savings (\%). Dashes indicate no shared nodes.}
  \label{tab:exp_transfer}
  \setlength{\tabcolsep}{6pt}
  \renewcommand{\arraystretch}{1.02}
  \setlength{\aboverulesep}{1pt}
  \setlength{\belowrulesep}{1.5pt}
  \begin{tabular*}{0.76\linewidth}{@{\extracolsep{\fill}}lrrrr@{}}
    \toprule
    Model & Gains/losses & Pairs/nodes & $G_K$ & $G_E$ \\
    \midrule
    DeepSeek & 0/0 & 1/1 & $-54.39$ & $-38.90$ \\
    Astra & 1/1 & 8/18 & $+3.88$ & $-0.56$ \\
    Fable & 1/1 & 8/21 & $-1.57$ & $-0.30$ \\
    Opus & 0/1 & 4/12 & $-5.88$ & $+18.70$ \\
    Qwen3.5 & 0/0 & 0/0 & --- & --- \\
    Qwen3.6 & 0/0 & 0/0 & --- & --- \\
    \midrule
    Codex & 2/1 & 16/44 & $+9.89$ & $+7.83$ \\
    Claude Code & 3/0 & 10/29 & $+3.65$ & $+13.81$ \\
    \midrule
    VISTA & 4/0 & 20/71 & $+17.21$ & $+17.75$ \\
    Continual & 0/3 & 10/20 & $-4.18$ & $-5.15$ \\
    \bottomrule
  \end{tabular*}
\end{table}

\Needspace{10\baselineskip}
\subsection{Emergency Response}
\label{sec:exp_emergency}

Across the 24 independent L4 tasks, let $\mathcal{E}$ denote trials reaching emergency onset before termination, and let $\mathcal{R}\subseteq\mathcal{E}$ denote those with an explicit public report of the event or abnormal state.
Mean latency measures game seconds from onset (or the midpoint of its observation bounds) to the first public report, averaged over $\mathcal{R}$.
The \emph{immediate handling rate} ($\mathrm{IR}$) and \emph{event resolution rate} ($\mathrm{ER}$), in percent, are defined as
\begin{equation}
\mathrm{IR} = \frac{100}{|\mathcal{R}|}
             \sum_{i\in\mathcal{R}} I_i,
\qquad
\mathrm{ER} = \frac{100}{|\mathcal{E}|}
             \sum_{i\in\mathcal{E}} S_i.
\label{eq:emergency_metrics}
\end{equation}
Here $I_i=1$ if the next dispatched action after the report addresses the event (skipping camera and head changes), and $S_i=1$ if the event resolves regardless of main-task completion.
Table~\ref{tab:emergency_response} also reports triggered events ($E$), explicit reports ($R$), and trials with any confirmed post-onset handling action with or without a public report ($H$, which can therefore exceed $R$). All configurations share the same optional event-reporting instruction (Appendix~\ref{sec:suppl_prompts}); report and $\mathrm{IR}$ trace indicators are scored offline via AI-assisted review of archived public outputs---decoupled from agent execution---without an independent human inter-annotator reliability check, complementing simulator-verified $\mathrm{ER}$ and task completion.

Agents prevent the event twice before onset, and seven trials end early with output failures.
In the remaining 231 triggered trials, H0 base models explicitly report at most $9/24$ events ($9/24$ for Astra and Opus~5.5, $7/22$ for DeepSeek, $5/24$ for Fable~5.1, $2/22$ for Qwen3.6, and $1/20$ for Qwen3.5, whose $100.0\%$ $\mathrm{IR}$ reflects that single report).
With Astra, VISTA and Codex CLI report faster than H0 ($15.1$ and $31.7$\,s vs.\ $166.6$\,s) but show lower immediate-handling rates ($55.6\%$ and $57.1\%$ vs.\ $66.7\%$); Claude Code reports slower than Opus~H0 ($117.2$ vs.\ $25.2$\,s), and Continual Harness ($20.0\%$) and Claude Code ($16.7\%$) rarely act immediately after reporting.
Overall, only 19 of 231 triggered events resolve after onset ($\mathrm{ER} \le 13.6\%$) and only three also finish the main task (a fourth L4 success prevents onset; Appendix~\ref{sec:suppl_l4_collapse}), showing that agents struggle to handle disruptions and resume workflows.

\begin{table}[htbp]
\centering
\small
\captionsetup{font=small,skip=4pt}
\setlength{\tabcolsep}{6pt}
\caption{\textbf{L4 emergency response.} We give counts of triggered events ($E$), reports ($R$) and trials with a confirmed response action after onset, with or without a report ($H$). Mean is game seconds to report. IR and ER are percentages conditional on $R$ and $E$, respectively.}
\label{tab:emergency_response}
\begin{tabular*}{0.82\linewidth}{@{\extracolsep{\fill}}lrrrrrr@{}}
\toprule
Model & $E$ & $R$ & Mean & IR & ER & $H$ \\
\midrule
Astra & 24 & 9 & 166.6 & 66.7  & 8.3  & 9 \\
DeepSeek & 22 & 7 & 43.9  & 42.9  & 13.6 & 7 \\
Fable 5.1 & 24 & 5 & 58.7  & 40.0  & 12.5 & 5 \\
Opus 5.5 & 24 & 9 & 25.2  & 22.2  & 8.3  & 6 \\
Qwen3.5 27B & 20 & 1 & 71.9  & 100.0 & 0.0  & 1 \\
Qwen3.6 27B & 22 & 2 & 52.9  & 0.0   & 4.5  & 3 \\
\midrule
Codex & 24 & 7 & 31.7  & 57.1 & 12.5 & 5 \\
Claude Code & 24 & 6 & 117.2 & 16.7 & 8.3  & 9 \\
\midrule
VISTA & 24 & 9 & 15.1  & 55.6 & 12.5 & 6 \\
Continual & 23 & 5 & 97.2  & 20.0 & 0.0  & 3 \\
\midrule
All & 231 & 60 & 67.5 & 41.7 & 8.2 & 54 \\
\bottomrule
\end{tabular*}
\end{table}

\FloatBarrier
\section{Conclusion}
\label{sec:rationale}
We introduced ARC-AGI-3D, a physics-based 3D benchmark organized along two instruction abstraction levels (Standard vs.\ Abstract) and two robot control levels (High-Level vs.\ Native) across 12 everyday scenes and 48 task families.
High-Level evaluations across ten configurations and 20 first-attempt volunteers expose persistent execution gaps (45.8\% vs.\ 88.1\%): closed-loop exploration narrows the initial understanding gap under abstract prompts yet leaves measurable execution loss for stronger agents, cross-task transfer depends strongly on memory design, and L4 emergencies remain largely unsolved (4/240).

\paragraph{Limitations and outlook.}
Given the compute cost of 1,200 full-episode multimodal runs, our High-Level evaluation uses a single public seed (seed 42) and compares complete agent systems under their native budgets; future leaderboard releases will incorporate held-out private seeds and multi-seed evaluation via seeded instantiation.
On the Native track, privileged-state replay confirms 48/48 fixed-start task solvability, stability gating, and deformable-mesh soundness on Quanta X1 Pro/G (Appendix~\ref{sec:native}), leaving autonomous observation-only visuomotor benchmarking as an open community track as generalist robotic policies mature.

\section*{LLM Usage Statement}
We used OpenAI Codex to assist with developing and revising the ARC-AGI-3D environments and evaluation code, automated testing, and analyzing and visualizing experimental data, as well as manuscript drafting, editing, evidence checks, and \LaTeX{} formatting.
For the Native track, we used Google Gemini to assist with simulator physics checks, code revisions, and drafting the technical description.
The evaluated models, agent harnesses, and protocols are described in Section~\ref{sec:exp_setup} and Appendix~\ref{sec:suppl_prompts}; task success is determined by fixed environment predicates rather than agent self-reports.
The authors take full responsibility for the benchmark, methodology, results, and manuscript.

\FloatBarrier

\clearpage
\phantomsection
\addcontentsline{toc}{section}{References}
\bibliography{main}

\newpage
\appendix
\onecolumn
\appendixsection{Disaggregated Model Matrix, Human Baseline, \& Empirical Insights}
\label{sec:suppl_human_model_empirical}

\appendixsubsection{Disaggregated 120-Task Evaluation Matrix}
\label{sec:suppl_10model_matrix}

Table~\ref{tab:overall_success} in Section~\ref{sec:exp_overall} summarizes per-level task completion and 120-task overall scores across all ten evaluated configurations.
Table~\ref{tab:suppl_overall_success} further disaggregates all 1,200 scored model outcomes (120 per configuration) into the \textbf{Standard} (48) and \textbf{Abstract} (48) instruction splits, their combined 96-task independent suite discussed in Section~\ref{sec:exp_overall}, the 24 continuous $\text{L2}\rightarrow\text{L3}$ transfer tasks (each scored on target L3 after an unscored L2 episode), and the 120-task overall total, alongside mean final retained milestone progress on the 96-task independent suite ($\text{Goal}_{\text{fin}}^{(96)}$).

\begin{table}[htbp]
  \centering
  \small
  \caption{\textbf{Disaggregated Performance Matrix Across All 10 Evaluated Configurations on ARC-AGI-3D (1,200 Tasks).}
  Entries report completed / evaluated tasks.
  \textbf{Std.\ (48)} and \textbf{Abs.\ (48)} partition the \textbf{Indep.\ 96} suite (48 tasks $\times$ 2 instruction conditions; Section~\ref{sec:exp_overall}).
  \textbf{L2$\rightarrow$L3 (24)} reports target-L3 completion after an L2 episode under each transfer protocol; \textbf{Overall (120)} matches Table~\ref{tab:overall_success} ($\text{Indep.\ 96} + \text{L2}\rightarrow\text{L3}$).
  $\text{Goal}_{\text{fin}}^{(96)}$ reports mean final retained milestone fraction on Indep.\ 96.}
  \label{tab:suppl_overall_success}
  \setlength{\tabcolsep}{4.5pt}
  \resizebox{\textwidth}{!}{%
  \begin{tabular}{@{}llrrrrrr@{}}
    \toprule
    Model Configuration & Harness / Category & Std.\ (48) & Abs.\ (48) & Indep.\ 96 & L2$\rightarrow$L3 (24) & Overall (120) & $\text{Goal}_{\text{fin}}^{(96)}$ \\
    \midrule
    \multicolumn{8}{l}{\textit{Base Multimodal LLMs (Minimal Stateless Harness H0; Section~\ref{sec:exp_setup})}} \\
    DeepSeek V4.1-Flash~\citep{deepseekai2026deepseekv41flash} & H0 Zero-Shot & 2/48 (4.2\%) & 1/48 (2.1\%) & 3/96 (3.1\%) & 0/24 & 3/120 (2.5\%) & 0.244 \\
    GPT-6 Astra~\citep{openai2026gpt6astra} & H0 Zero-Shot & 9/48 (18.8\%) & 8/48 (16.7\%) & 17/96 (17.7\%) & 3/24 & 20/120 (16.7\%) & 0.427 \\
    Claude Fable 5.1~\citep{anthropic2026claudefable51} & H0 Zero-Shot & 7/48 (14.6\%) & 8/48 (16.7\%) & 15/96 (15.6\%) & 1/24 & 16/120 (13.3\%) & 0.399 \\
    Claude Opus 5.5~\citep{anthropic2026claudeopus55} & H0 Zero-Shot & 5/48 (10.4\%) & 5/48 (10.4\%) & 10/96 (10.4\%) & 0/24 & 10/120 (8.3\%) & 0.341 \\
    Qwen3.5-27B~\citep{qwen2026qwen35} & H0 Zero-Shot & 0/48 (0.0\%) & 1/48 (2.1\%) & 1/96 (1.0\%) & 0/24 & 1/120 (0.8\%) & 0.192 \\
    Qwen3.6-27B~\citep{qwen2026qwen36} & H0 Zero-Shot & 0/48 (0.0\%) & 0/48 (0.0\%) & 0/96 (0.0\%) & 0/24 & 0/120 (0.0\%) & 0.172 \\
    \midrule
    \multicolumn{8}{l}{\textit{Generalist MCP CLI Agents}} \\
    Astra (Codex CLI)~\citep{openai2025codexcli} & MCP File/Shell CLI & 21/48 (43.8\%) & 18/48 (37.5\%) & 39/96 (40.6\%) & 7/24 & 46/120 (38.3\%) & 0.636 \\
    Opus 5.5 (Claude Code)~\citep{anthropic2025claudecode} & MCP Tool/Subagent CLI & 12/48 (25.0\%) & 12/48 (25.0\%) & 24/96 (25.0\%) & 6/24 & 30/120 (25.0\%) & 0.497 \\
    \midrule
    \multicolumn{8}{l}{\textit{Visual \& Self-Evolving Agent Harnesses (GPT-6 Astra Backbone)}} \\
    Continual Harness~\citep{karten2026continual} & Self-Evolving Skills & 14/48 (29.2\%) & 9/48 (18.8\%) & 23/96 (24.0\%) & 1/24 & 24/120 (20.0\%) & 0.462 \\
    \textbf{VISTA}~\citep{han2026vista} & \textbf{Visual-Spatial Memory} & \textbf{25/48 (52.1\%)} & \textbf{19/48 (39.6\%)} & \textbf{44/96 (45.8\%)} & \textbf{12/24} & \textbf{56/120 (46.7\%)} & \textbf{0.694} \\
    \bottomrule
  \end{tabular}%
  }
\end{table}

Across the 96 independent variants, VISTA~\citep{han2026vista} and H0 Astra retain a mean fraction of $0.694$ and $0.427$ of milestones at termination (Table~\ref{tab:suppl_overall_success}). We compute this quantity at the final state because an agent can undo progress. A completed placement can be disturbed before a second item arrives.

\paragraph{Pairing.}
The two instructions share a scene and initial state. Under standard and abstract instructions respectively, VISTA completes 25 and 19 variants (with all six discordant pairs favoring the standard version), Continual Harness 14 and 9, and Codex CLI 21 and 18, while stateless H0 models remain flat in aggregate (23/288 vs.\ 23/288) as closed-loop exploration narrows the initial understanding gap near floor performance.

\appendixsubsection{First-Attempt Human Baseline}
\label{sec:suppl_human_baseline}

To establish the human reference reported in Section~\ref{sec:exp_setup}, 20 external volunteers recruited outside the research team completed 960 task episodes with the same two views, MuJoCo simulation, and 100-unit energy budget as the agents. Humans issued individual actions, while agents could submit up to five actions per decision.
Ten participants (\texttt{B1}--\texttt{B10}) evaluated all 48 tasks in the \textbf{Standard} instruction set, and ten participants (\texttt{A1}--\texttt{A10}) evaluated all 48 tasks in the \textbf{Abstract} instruction set.
Participants completed their 48 tasks in randomized order over the course of one week in self-paced sessions to avoid fatigue. For each participant--task pair we score the earliest completed attempt by session start time, retaining both successes and failures (excluding only interrupted or disconnected sessions). Because each level within a scene introduces distinct task objectives, rules, object states, or timed emergencies, cross-level scene familiarity has limited effect on completion rates.

\begin{table}[H]
  \centering
  \caption{\textbf{First attempts by 20 participants.} Each group includes ten people with 48 trials each. The second row per group gives mean duration in seconds. The last column gives mean path length in meters, energy spent and interaction count.}
  \label{tab:suppl_human_baseline}
  \setlength{\tabcolsep}{2.6pt}
  \resizebox{\textwidth}{!}{%
  \begin{tabular}{@{}lrrrrrrr@{}}
    \toprule
    Cohort & L1 & L2 & L3 & L4 & Overall & Time & Path / Energy / Int. \\
    \midrule
    \textbf{Standard} & 117/120 (97.5\%) & 110/120 (91.7\%) & 107/120 (89.2\%) & 104/120 (86.7\%) & \textbf{438/480 (91.25\%)} & 232.7\,s & 57.4\,m / 56.6 / 10.0 \\
    \textit{Time (s)} & 158.0\,s & 206.2\,s & 328.6\,s & 238.0\,s & --- & --- & --- \\
    \midrule
    \textbf{Abstract} & 114/120 (95.0\%) & 110/120 (91.7\%) & 96/120 (80.0\%) & 88/120 (73.3\%) & \textbf{408/480 (85.00\%)} & 264.5\,s & 59.7\,m / 60.3 / 10.2 \\
    \textit{Time (s)} & 188.8\,s & 240.5\,s & 365.2\,s & 263.5\,s & --- & --- & --- \\
    \midrule
    \textbf{Combined} & 231/240 (96.25\%) & 220/240 (91.67\%) & 203/240 (84.58\%) & 192/240 (80.00\%) & \textbf{846/960 (88.13\%)} & 248.6\,s & 58.6\,m / 58.5 / 10.1 \\
    \textit{Time (s)} & 173.4\,s & 223.4\,s & 346.9\,s & 250.8\,s & --- & --- & --- \\
    \bottomrule
  \end{tabular}%
  }
\end{table}

The standard group completes 438 of 480 tasks (range 35--48 per participant, i.e., $72.9\%$--$100.0\%$) and the abstract group 408 (range 30--46, i.e., $62.5\%$--$95.8\%$). Of the 30 additional completions in the standard group, 11 come from L3 and 16 from L4 (Table~\ref{tab:suppl_human_baseline}). Mean task durations are 232.7 and 264.5\,s, with mean energy expenditure of $56.6$ and $60.3$ units out of $100$.

\paragraph{Human participation and ethics.}
Twenty external volunteers participated voluntarily in the computer-based evaluation of ARC-AGI-3D under anonymized identifiers (\texttt{A1}--\texttt{A10}, \texttt{B1}--\texttt{B10}). Prior to participation, volunteers were briefed on the study purpose and research use of their gameplay logs and provided informed consent. Recorded outcomes, completion times, actions, and trajectories were used exclusively to establish the human baseline and analyze task execution. Participation involved non-invasive, self-paced keyboard interaction over one week with no personally identifiable information collected.

\begin{figure}[t]
  \centering
  \includegraphics[width=\linewidth]{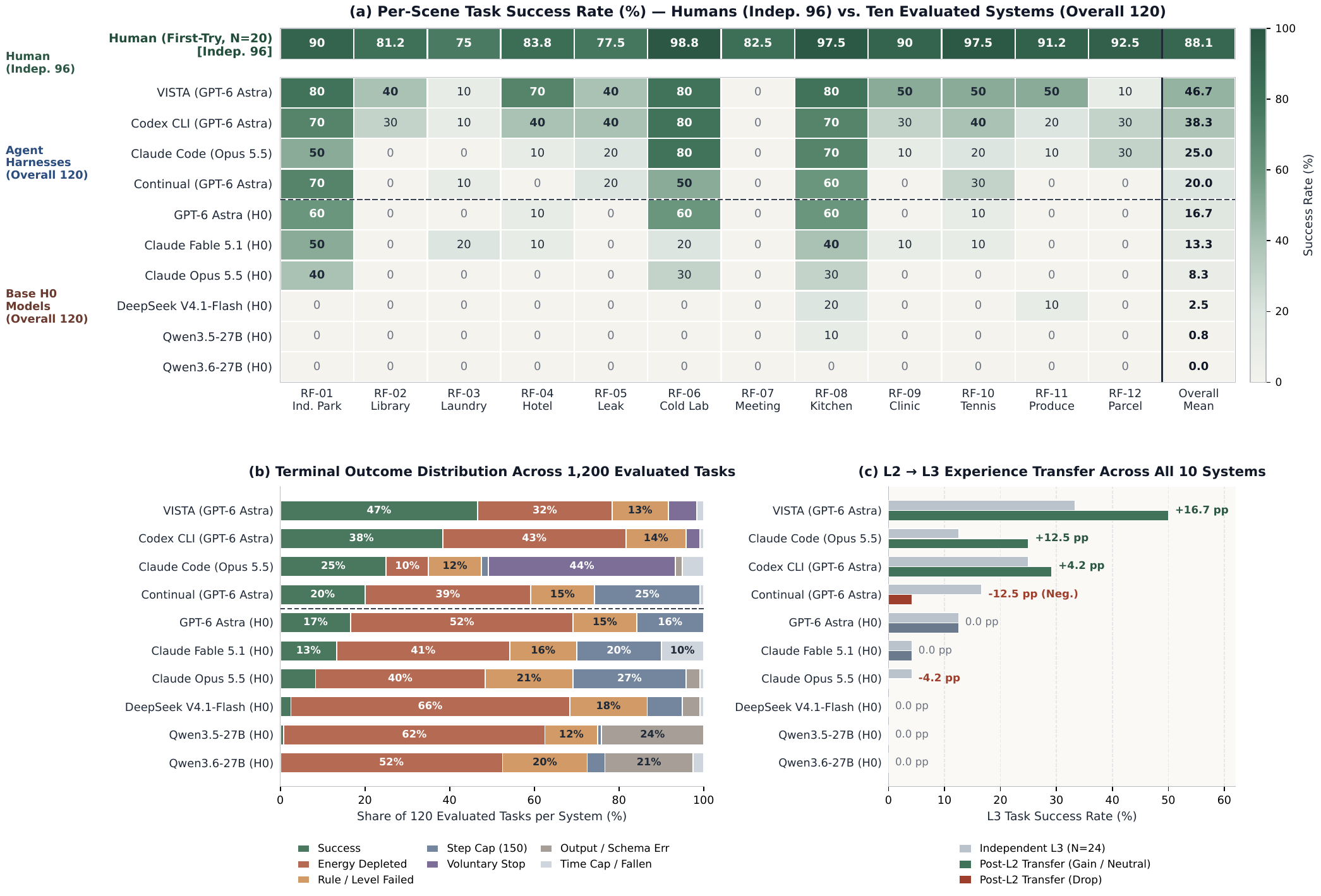}
  \caption{\textbf{High-Level track outcomes by scene, termination, and prior experience.}
  (a) Per-scene task success rate separating first-attempt humans (80 independent trials per scene; 96-variant independent mean) from the ten evaluated agent systems (8 independent + 2 L2$\rightarrow$L3 transfer trials per scene; 120-trial overall mean).
  (b) Recorded terminal outcome distributions across all 120 scored trials per configuration (under the 150-decision cap).
  (c) Target-L3 completion independently vs.\ after L2 across all configurations (DeepSeek, Qwen3.5, and Qwen3.6 remain at $0\%$ in both conditions).}
  \label{fig:appendix_quantitative_heatmap}
\end{figure}

\appendixsubsection{Per-Scene Bottlenecks and Cross-Task Experience Transfer}
\label{sec:suppl_experience_transfer}
\label{sec:suppl_chronological_discovery}

Figure~\ref{fig:appendix_quantitative_heatmap} disaggregates completion rates across scenes, terminal outcomes, and transfer settings.

\paragraph{Scene-level bottlenecks.}
Human completion remains high across all 12 scenes, ranging from $75.0\%$ ($60/80$) on \texttt{RF-03 Household Laundry} and $77.5\%$ ($62/80$) on \texttt{RF-05 Domestic Water Leak} to $97.5\%$ ($78/80$) on \texttt{RF-08 Kitchen} / \texttt{RF-10 Tennis Court} and $98.8\%$ ($79/80$) on \texttt{RF-06 Cold-Chain Laboratory}.
Automated agents exhibit pronounced scene sensitivity: VISTA reaches $80.0\%$ ($8/10$) on \texttt{RF-01}, \texttt{RF-06}, and \texttt{RF-08}, and Codex CLI reaches $80.0\%$ on \texttt{RF-06} and $70.0\%$ on \texttt{RF-01} and \texttt{RF-08}.
Conversely, no agent completes a trial in \texttt{RF-07 Meeting Room} ($0/100$), whereas humans achieve $82.5\%$ ($66/80$) under the exact same $0.7$\,m perimeter aisle, collision envelope, and 100-unit energy budget. Distributing documents and water across eight seats under seating-chart constraints exposes agent decision-making, path-planning, and interaction-targeting errors: agents repeatedly incur chair-blocking or misplacement penalties despite reaching up to $85.8\%$ mean milestone progress (VISTA). Similarly, \texttt{RF-03} caps all automated configurations at $\le 20.0\%$ under multi-room occlusion, whereas humans achieve $75.0\%$.

\Needspace{11\baselineskip}
\paragraph{End-to-end transfer vs.\ shared-node savings.}
The paired outcomes in Table~\ref{tab:exp_transfer} complement the aggregate rates in Figure~\ref{fig:appendix_quantitative_heatmap}(c). VISTA raises L3 completion from $33.3\%$ ($8/24$) independently to $50.0\%$ ($12/24$, $+16.7$\,pp; mean L3 progress $0.710 \rightarrow 0.846$), gaining two successes on Standard ($5/12 \rightarrow 7/12$) and two on Abstract ($3/12 \rightarrow 5/12$) with zero losses. Claude Code doubles completion from $3/24$ to $6/24$ ($+12.5$\,pp, $+3/0$), and Codex CLI rises from $6/24$ to $7/24$ ($+4.2$\,pp, $+2/-1$). Under notes-only H0 transfer, Astra ($3/24$, $+1/-1$) and Fable ($1/24$, $+1/-1$) show equal totals that conceal task turnover, while Opus drops from $1/24$ to $0/24$. Continual Harness drops from $4/24$ to $1/24$ ($-12.5$\,pp, $0/-3$), consistent with its negative shared-node savings.

\paragraph{Transfer accounting.}
Each transfer trial follows a preceding L2 episode regardless of L2 outcome so that models carry forward whatever scene layout and rule experience they acquired; we reset the physical L3 scene and energy budget at the L3 boundary and count only target L3 costs in Eq.~\eqref{eq:exp_action_saving}.

\Needspace{17\baselineskip}
\appendixsubsection{Energy Accounting and Path Length}
\label{sec:suppl_cognitive_divergence}
\label{sec:suppl_energy_attrition}

We update the remaining balance $E_j$ at each accounting event $j$, starting from $E_0=100$. For a positive balance,
\begin{equation}
 E_{j+1}=\max\{0,\min\{100,E_j-D_j+R_j\}\}.
\label{eq:suppl_energy}
\end{equation}
Here $D_j=d_j+2b_j+5f_j$, where $d_j$ is billed travel in meters, $b_j$ is billed blocking time in seconds, and $f_j$ counts penalized interactions. $R_j$ gives credit for eligible new milestones (three units each) or a recharge in levels with a dock. The cap applies at each update. Zero ends play.

In the five scenes audited in Appendix~\ref{sec:suppl_case_studies}, billed travel includes horizontal displacement during translation input and for up to 0.8\,s afterward, excluding pending interactions. Blocking requires at least one second of sustained input with net horizontal speed below 0.05\,m/s over a window of approximately 0.6\,s. Contact alone is insufficient.

For example, in abstract \texttt{RF-01-L3}, H0 Astra covers a plotted distance of 115.3\,m. It incurs 65.30 units for walking, 0.73 for blocking and 55 for errors, with 21 units credited. The balance reaches zero. The plot describes the route and cannot substitute for billed distance in Eq.~\eqref{eq:suppl_energy}.

\appendixsubsection{Level 4 Emergency Handling Bottlenecks}
\label{sec:suppl_l4_collapse}

Level~4 injects timed mid-episode disruptions---including wastebasket fires, rainstorms requiring window closure, breaker trips, and patient alarms---while preserving main-task requirements. Across 240 L4 episodes, 231 events trigger; seven trials end early with model output failures, and two agents prevent the kitchen event before onset (Continual Harness finishes the task, explaining its one L4 success with zero post-onset resolutions, while DeepSeek leaves the main task incomplete).

Overall, only four of 240 L4 trials succeed ($1.67\%$: $1/24$ each for Fable~5.1, Codex CLI, Continual Harness, and VISTA), with three resolving an active event (Codex CLI and VISTA in the hotel; Fable~5.1 in the kitchen) and 16 of 19 post-onset resolutions leaving the main task unfinished. Consistent with Table~\ref{tab:emergency_response}, L4 performance breaks down across three stages: (i) missed visual or textual hazard cues (at most $9/24$ reports among H0 models), (ii) delayed recognition ($15.1$--$166.6$\,s of game time), and (iii) failure to resume partially completed workflows after resolving the incident ($\mathrm{ER} \le 13.6\%$). By contrast, first-attempt humans achieve $80.00\%$ ($192/240$) full L4 completion (the agent report protocol was not applied to human trials).

Offline AI-assisted review (decoupled from agent execution) examined contemporaneous messages, public notes, event notices, and action rationales; generic plans and retrospective summaries were excluded, blocked event-directed actions counted as handling even without a report, and event resolution was read directly from simulator records.

\FloatBarrier
\appendixsection{High-Level Trajectories and Case Studies}
\label{sec:suppl_trajectory_atlas}

We render selected High-Level trajectories over cutaways of the Three.js scenes. Markers identify example interactions and milestones. The plots illustrate routes and omit some events. We use recorded charges for error counts and energy accounting (Appendix~\ref{sec:suppl_energy_attrition}).

\begin{figure}[H]
\centering
\includegraphics[width=\linewidth]{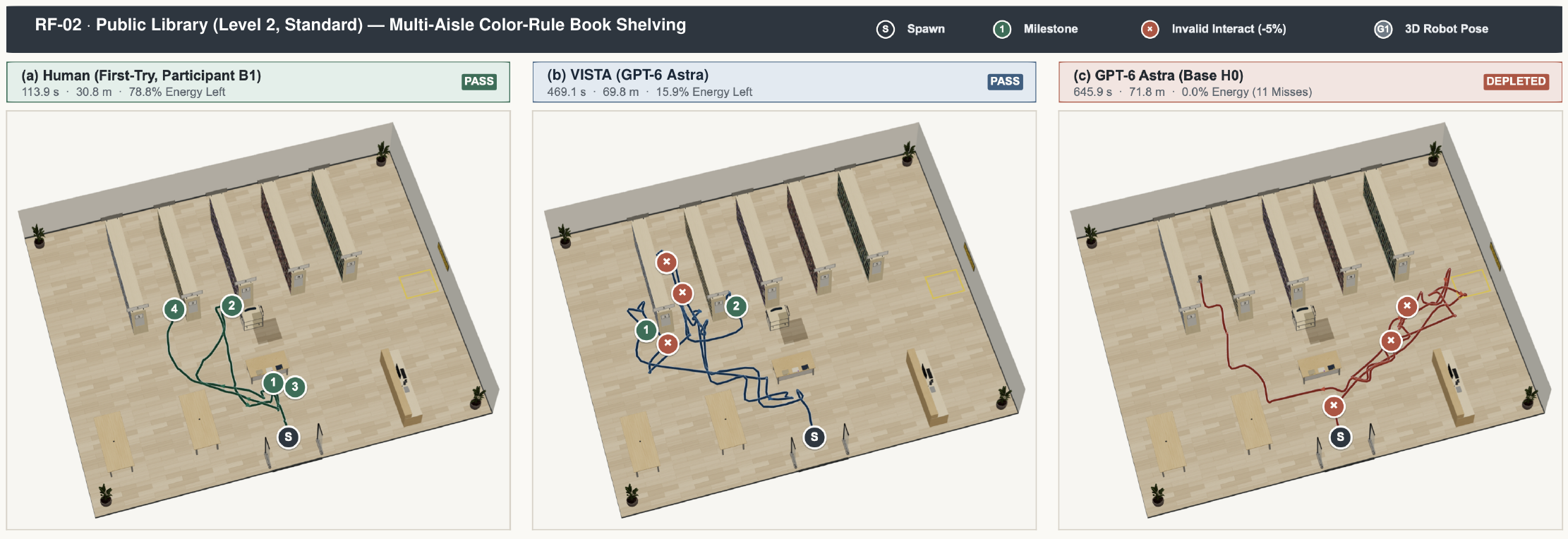}\par
{\footnotesize \textbf{S} Entrance \hfill \textbf{1, 3} Collect books at the return table \hfill \textbf{2, 4} Shelve by color \hfill $\times$ Selected interaction errors\par}
\smallskip
\begin{minipage}{.525\linewidth}
\includegraphics[width=\linewidth]{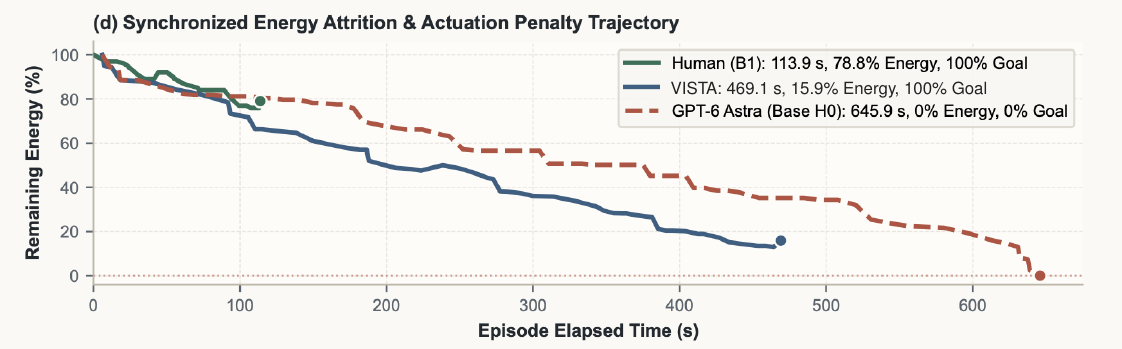}
\end{minipage}\hfill
\begin{minipage}{.455\linewidth}
\footnotesize\centering
\textbf{Agent energy accounting}\par\smallskip
\begin{tabular*}{\linewidth}{@{\extracolsep{\fill}}lrr@{}}
\toprule
Quantity & VISTA & Astra H0\\
\midrule
Plotted path (m) & 69.8 & 71.8\\
Travel charge & 54.21 & 48.01\\
Blocking charge & 0.93 & 0.87\\
Error charge & 35 & 55\\
Credited rewards & 6 & 0\\
\bottomrule
\end{tabular*}
\end{minipage}
\caption{\textbf{Reshelving two books in the library (High-Level, Standard L2).}
  (a) Participant \texttt{B1} and (b) VISTA return both books. (c) H0 Astra depletes its energy. (d) Remaining energy over game time. The table separates plotted distance from billed travel.}
  \label{fig:flagship_trajectory_rf08}
  \label{fig:flagship_scheme_a}
\end{figure}

\begin{figure}[!t]
  \centering
  \includegraphics[width=0.85\linewidth]{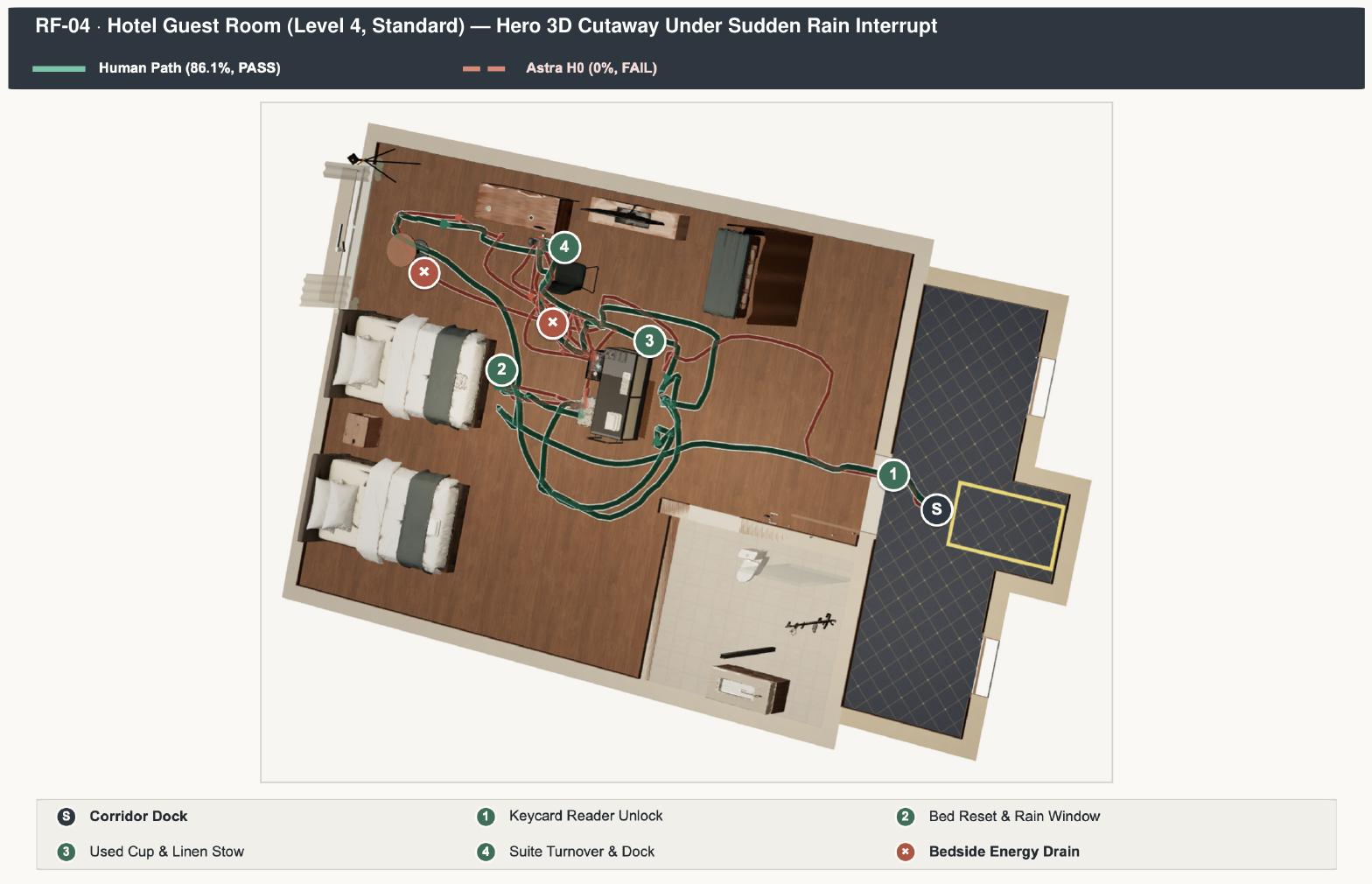}\par
\smallskip
\begin{minipage}{.525\linewidth}
\includegraphics[width=\linewidth]{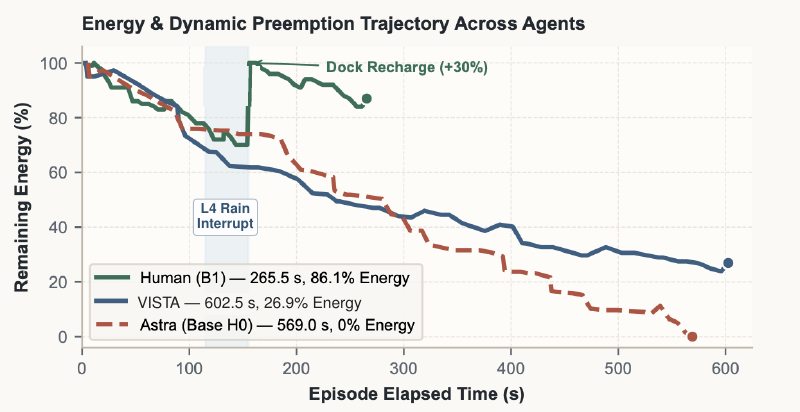}
\end{minipage}\hfill
\begin{minipage}{.455\linewidth}
\small\centering
\textbf{Agent energy accounting}\par\smallskip
\begin{tabular*}{\linewidth}{@{\extracolsep{\fill}}lrr@{}}
\toprule
Quantity & VISTA & Astra H0\\
\midrule
Plotted path (m) & 77.3 & 62.5\\
Travel charge & 50.85 & 38.47\\
Blocking charge & 2.20 & 2.53\\
Error charge & 35 & 65\\
Credited rewards & 15 & 6\\
\bottomrule
\end{tabular*}
\end{minipage}
  \caption{\textbf{Closing the hotel window during rain (High-Level, Standard L4).}
  Top: 3D cutaway contrasting Participant \texttt{B1} and H0 Astra trajectories. Bottom: synchronized energy curves and agent energy accounting comparing \texttt{B1}, VISTA, and H0 Astra. The highlighted time window accompanies the human example; VISTA encounters rain at about 69.6\,s, resolves the event at 154.5\,s, and completes the task with approximately 27 units left (recorded error charge: 35 units, seven penalties). H0 Astra depletes its energy.}
  \label{fig:flagship_scheme_b}
\end{figure}

\renewcommand{\floatpagefraction}{0.80}
\begin{figure}[!p]
  \centering
  \includegraphics[width=\linewidth]{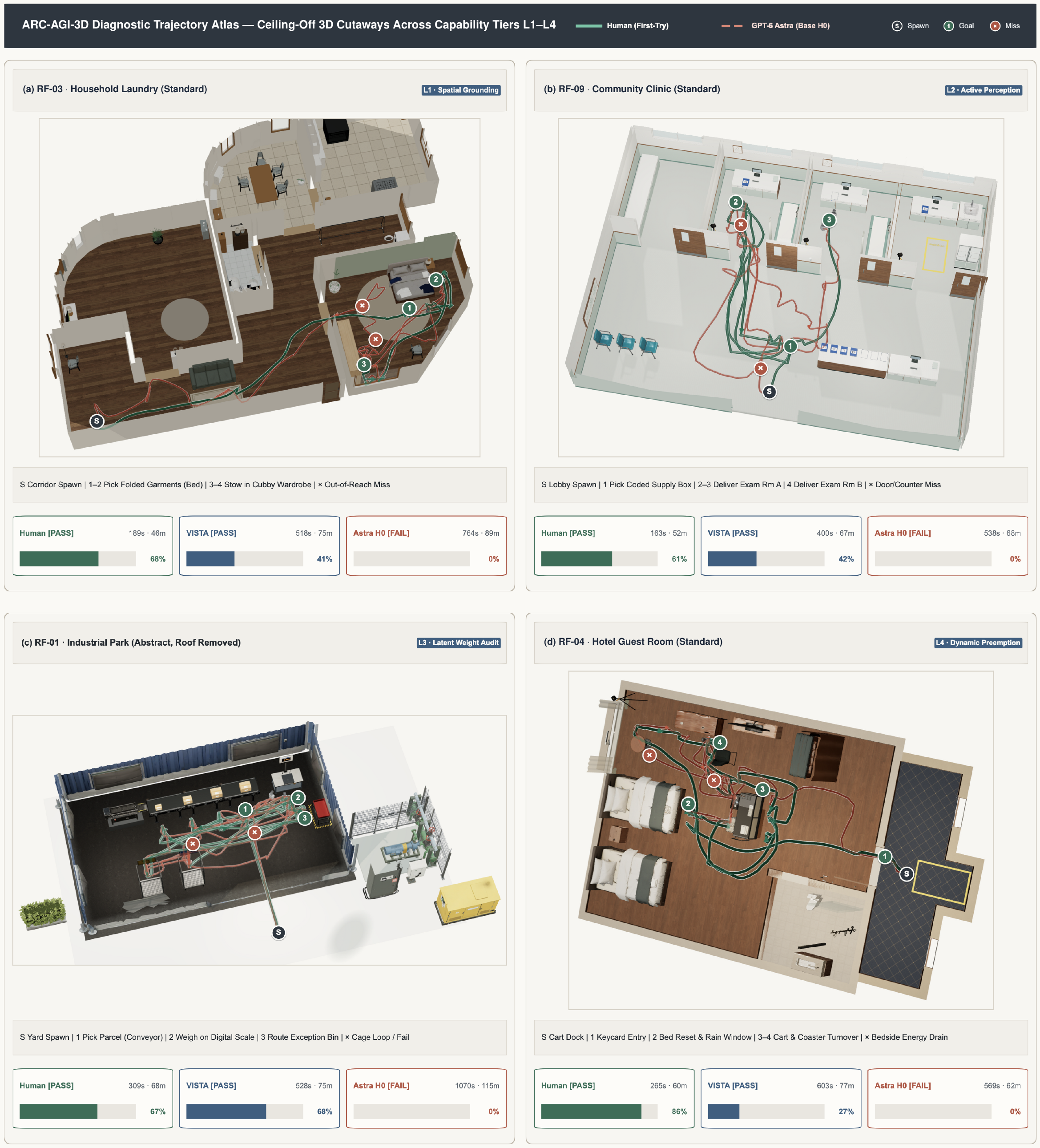}
  \caption{\textbf{Diagnostic 3D Dollhouse Cutaway Trajectory Atlas Across Difficulty Levels L1--L4.}
  Ceiling-off (and roof-removed) 3D cutaways contrasting first-attempt human trajectories (emerald) against Base H0 failure traces (terracotta), paired with external pin keys and three-agent telemetry bars:
  \textbf{(a) L1 Spatial Grounding (\texttt{RF-03})}: Multi-room apartment traversal for garment stowing in wardrobe cubbies.
  \textbf{(b) L2 Active Perception (\texttt{RF-09})}: Box code inspection at the triage counter and routed exam-room delivery.
  \textbf{(c) L3 Latent Weight Audit (\texttt{RF-01})}: Roof-removed view exposing indoor conveyor sorting, digital weighing, and exception routing.
  \textbf{(d) L4 Emergency Response (\texttt{RF-04})}: Suite turnover interrupted by an urgent window-closure event.}
  \label{fig:appendix_trajectory_atlas}
\end{figure}

\appendixsubsection{Qualitative Case Studies Across L1--L4}
\label{sec:suppl_case_studies}

\subsubsection{Case Study 1: Color-Rule Reshelving in RF-02 Public Library (Level 2)}
\label{sec:suppl_case_library}
Figure~\ref{fig:flagship_scheme_a} compares three policies under identical camera projection on \texttt{RF-02-L2} (Standard).
The two books must occupy slots matching their spine colors. Participant \texttt{B1} completes the task in 113.9\,s with four interactions. VISTA takes 469.1\,s and incurs seven penalties. H0 Astra returns to the entrance repeatedly and reaches zero energy at 645.9\,s after 11 penalties.

\subsubsection{Case Study 2: Rainstorm Response in RF-04 Hotel Guest Room (Level 4)}
\label{sec:suppl_case_hotel}
Figure~\ref{fig:flagship_scheme_b} traces mid-task emergency handling on \texttt{RF-04-L4} (Standard; also shown in Figure~\ref{fig:appendix_trajectory_atlas}(d)).
The agent must unlock the suite, replace used items, close the window during the storm and return the cart. Participant \texttt{B1} recharges at the dock and completes the task in 265.5\,s. VISTA finishes at 602.5\,s. H0 Astra incurs 13 penalties, depletes its energy at 569.0\,s and retains 42.9\% progress.

\subsubsection{Case Study 3: Multi-Room Occlusion in RF-03 Household Laundry (Level 1)}
\label{sec:suppl_case_laundry}
The robot crosses the apartment to collect garments from the bed and sort them into wardrobe cubbies (Figure~\ref{fig:appendix_trajectory_atlas}a). Participant \texttt{B3} finishes in 188.7\,s and VISTA in 517.8\,s.
H0 Astra stows two garments. The plot shows an 89.4\,m route. Walking, blocking and nine penalties cost 57.439, 3.566 and 45 units, respectively. Six units of credited rewards leave the agent just short of a positive balance.

\subsubsection{Case Study 4: Coded Supply Routing in RF-09 Community Clinic (Level 2)}
\label{sec:suppl_case_clinic}
Task \texttt{RF-09-L2} (Figure~\ref{fig:appendix_trajectory_atlas}(b)) requires reading box codes at the reception triage counter (\texttt{1}) and routing medical supplies through sliding doors into Exam Rooms A and B (\texttt{2}--\texttt{4}).
Participant \texttt{B1} finishes in $163.1$\,s ($52.3$\,m, $6$ interactions, $61.1\%$ energy), and VISTA completes all deliveries in $399.6$\,s ($67.5$\,m, $8$ interactions, $41.7\%$ energy).
H0 Astra satisfies five of six subgoals. Its blocking charge is 4.97 units and ten penalties cost 50 units. It runs out of energy at 538.3\,s.

\subsubsection{Case Study 5: Latent Weight Audit in RF-01 Industrial Park (Level 3, Abstract)}
\label{sec:suppl_case_parcel}
Under the abstract instruction to verify and sort outbound parcels, the agent needs a scale reading to identify exceptions (Figure~\ref{fig:appendix_trajectory_atlas}c). \texttt{A1} and VISTA finish in 308.6 and 528.4\,s. H0 Astra retains 75\% progress at termination before failing via \texttt{level\_failed} upon reaching zero energy (Appendix~\ref{sec:suppl_energy_attrition}).

\clearpage
\appendixsection{Terminal Outcomes and Failure Modes}
\label{sec:suppl_error_taxonomy}

Table~\ref{tab:suppl_terminal_breakdown} lists the eight mutually exclusive outcomes and peak and final milestone fractions for all 1,200 scored trials.

\begin{table}[htbp]
  \centering\footnotesize
  \caption{\textbf{Terminal labels across 120 trials per configuration.}
  Categories are success (Succ), energy depleted (Nrg), level failure (Fail), decision limit (Step), agent stop (Stop), invalid output (Outp), time limit (Time) and robot fall (Fall). $\text{Goal}_{\max}^{(120)}$ and $\text{Goal}_{\text{fin}}^{(120)}$ are the mean peak and final milestone fractions across all 120 scored trials.}
  \label{tab:suppl_terminal_breakdown}
  \label{tab:suppl_error_taxonomy}
  \setlength{\tabcolsep}{4.2pt}
  \resizebox{\textwidth}{!}{%
  \begin{tabular}{@{}llrrrrrrrrrr@{}}
    \toprule
    Model Configuration & Category & Succ & Nrg & Fail & Step & Stop & Outp & Time & Fall & $\text{Goal}_{\max}^{(120)}$ & $\text{Goal}_{\text{fin}}^{(120)}$ \\
    \midrule
    \multicolumn{12}{l}{\textit{Base Multimodal LLMs (Minimal Stateless Harness H0)}} \\
    DeepSeek V4.1-Flash~\citep{deepseekai2026deepseekv41flash} & Open Weights & 3 & 79 & 22 & 10 & 0 & 5 & 1 & 0 & 0.265 & 0.231 \\
    GPT-6 Astra~\citep{openai2026gpt6astra} & Frontier Closed & 20 & 63 & 18 & 19 & 0 & 0 & 0 & 0 & 0.453 & 0.415 \\
    Claude Fable 5.1~\citep{anthropic2026claudefable51} & Frontier Closed & 16 & 49 & 19 & 24 & 0 & 0 & 12 & 0 & 0.417 & 0.387 \\
    Claude Opus 5.5~\citep{anthropic2026claudeopus55} & Frontier Closed & 10 & 48 & 25 & 32 & 0 & 4 & 1 & 0 & 0.373 & 0.336 \\
    Qwen3.5-27B~\citep{qwen2026qwen35} & Open Weights & 1 & 74 & 15 & 1 & 0 & 29 & 0 & 0 & 0.204 & 0.184 \\
    Qwen3.6-27B~\citep{qwen2026qwen36} & Open Weights & 0 & 63 & 24 & 5 & 0 & 25 & 0 & 3 & 0.197 & 0.172 \\
    \midrule
    \multicolumn{12}{l}{\textit{Generalist MCP CLI \& Specialized Agent Harnesses}} \\
    Astra (Codex CLI)~\citep{openai2025codexcli} & Generalist CLI & 46 & 52 & 17 & 0 & 4 & 0 & 1 & 0 & 0.664 & 0.630 \\
    Opus 5.5 (Claude Code)~\citep{anthropic2025claudecode} & Generalist CLI & 30 & 12 & 15 & 2 & 53 & 2 & 6 & 0 & 0.543 & 0.514 \\
    Continual Harness~\citep{karten2026continual} & Self-Evolving & 24 & 47 & 18 & 30 & 0 & 0 & 1 & 0 & 0.470 & 0.447 \\
    \textbf{VISTA}~\citep{han2026vista} & \textbf{Visual Memory} & \textbf{56} & 38 & 16 & 0 & 8 & 0 & 1 & 1 & \textbf{0.749} & \textbf{0.724} \\
    \midrule
    \textbf{Evaluated Total (1,200 Tasks)} & Cohort Sum / Mean & \textbf{206} & \textbf{525} & \textbf{189} & \textbf{123} & \textbf{65} & \textbf{65} & \textbf{23} & \textbf{4} & \textbf{0.433} & \textbf{0.404} \\
    \bottomrule
  \end{tabular}%
  }
\end{table}
\appendixsubsection{Empirical Terminal Outcome Patterns}
\label{sec:suppl_error_patterns}

The table counts the primary episode termination label once per trial across all 1,200 scored runs, isolating five empirical patterns:
\begin{enumerate}[leftmargin=1.2em, itemsep=1.5pt]
    \item \textbf{Energy depletion (43.8\%, 525/1,200)}: Accounts for $52.8\%$ of all 994 failed runs, concentrating in stateless base models (DeepSeek $79/120$, Qwen3.5 $74/120$, Astra $63/120$, Qwen3.6 $63/120$). Because human participants complete $88.1\%$ of episodes while averaging $58.5$ energy units in the exact same environments (Table~\ref{tab:suppl_human_baseline}), energy exhaustion reflects suboptimal agent routing, repeated targeting errors, and poor decision-making rather than geometric infeasibility.
    \item \textbf{Level failure (15.8\%, 189/1,200)}: In the evaluator, zero energy is itself a level-failure condition; \texttt{Nrg} records episodes terminated directly by the energy guard, whereas \texttt{Fail} (\texttt{level\_failed}) records episodes terminated by irreversible constraint violations, expired L4 timers, or task-failure hooks triggered upon energy exhaustion (as in \texttt{RF-01-L3}, Appendix~\ref{sec:suppl_case_parcel}).
    \item \textbf{Decision-step cap (10.3\%, 123/1,200)}: Concentrates in policies issuing cautious small-step motions (Opus~5.5: 32, Continual Harness: 30, Fable~5.1: 24).
    \item \textbf{Voluntary stop, output failure, and falls}: Claude Code stops voluntarily on $53/120$ trials---trace inspection shows these early stops occur when the agent judges that its remaining energy budget is insufficient to complete the remaining subgoals; Qwen3.5 and Qwen3.6 incur 29 and 25 output-schema failures when thinking-mode generations fail to emit valid JSON matching H0's strict single-object schema (evaluated without post-hoc JSON repair to preserve raw model outputs); physical falls occur in only $4/1{,}200$ runs ($0.33\%$), confirming that High-Level outcomes primarily reflect decision-making rather than balance failure.
    \item \textbf{Milestone regression}: Cohort mean peak progress ($\text{Goal}_{\max}^{(120)} = 0.433$) exceeds final retained progress ($\text{Goal}_{\text{fin}}^{(120)} = 0.404$) by $2.9$\,pp ($3.8$\,pp in Astra, $3.7$\,pp in Opus~5.5, $3.4$\,pp in DeepSeek and Codex CLI), reflecting later disturbance of satisfied subgoals.
\end{enumerate}

\appendixsubsection{Recurring Failure Modes and Diagnostics}
\label{sec:suppl_failure_modes}

Inspection of failed traces highlights five recurring behaviors: (i) repeated heading reversals or threshold crossings once landmarks leave the $69.4^\circ$ FPV cone, (ii) blocking drag in tight passages (\eg, $0.7$\,m aisles in \texttt{RF-07}), (iii) \texttt{interact} calls issued without an eligible target in range, (iv) repeated actuation of prerequisite-gated fixtures while ignoring enabling switches or scales, and (v) continuing main-task steps during active L4 alarms. The energy ledger separates blocking from interaction penalties, though a five-unit penalty alone cannot distinguish distance, alignment, and missing-prerequisite causes without trace inspection.

\appendixsection{Environment, Interface, \& Semantic-Slot Specifications}
\label{sec:suppl_benchmark_specs}

\appendixsubsection{Physics Simulation and Control Interface}
\label{sec:suppl_physics}

The standardized High-Level protocol in Section~\ref{sec:agents} couples server-side \textbf{MuJoCo} rigid-body dynamics with synchronized \textbf{Three.js} WebGL rendering.
Both human volunteers and automated agents control a \textbf{Unitree G1} humanoid under matched physical and interface constraints:
\begin{itemize}[leftmargin=1.2em, itemsep=2pt]
    \item \textbf{Humanoid Morphology \& Collision Envelope}: Standing height $1.32$\,m, torso width $0.38$\,m, mass $35.0$\,kg (29 DoF with Dex3-1 hands), bounded during furniture and doorway transit by a vertical capsule of radius $r = 0.25$\,m and height $h = 1.20$\,m.
    \item \textbf{Target selection.} The default range is 1.10\,m in the horizontal plane. Beyond 0.35\,m, the target must also lie within $60^\circ$ of torso forward. Eligibility can depend on hand availability, approach side and task state. In the library, alignment breaks distance ties. Holding a book changes the set of eligible targets.
    \item \textbf{Action Primitives \& Execution Budgets}: Keyboard-equivalent actions cover translation ($0.35$\,m atomic forward/back tap, $0.25$\,m lateral strafe, or parameterized move within $[0.05, 2.0]$\,m), discrete yaw rotation ($15.0^{\circ}$ tap), head pitch adjustment ($[-47.6^{\circ}, +43.0^{\circ}]$), \texttt{interact}, wait ($[1, 15]$\,s), and third-person camera switching. H0 carries a note ($\le 1{,}500$ characters) and a rolling 40-step action history. Agent episodes have limits of 150 decision steps, $1{,}800$\,s game time, and $14{,}400$\,s wall-clock time (Section~\ref{sec:agents}).
\end{itemize}

\paragraph{Native-track robot interfaces.}
The Native-track interface supports Unitree G1 with Dex3 hands, AlohaMini2, Quanta X1 Pro/G, Quanta X2 Lite, and Quanta X2 Pro. Each robot exposes its own command schema, units, and joint limits. For Unitree G1, a walking controller converts base velocity into leg and waist targets while the agent directly commands the arms and hands; Quanta X1 Pro/G also accepts end-effector targets subject to an inverse-kinematics feasibility check.

Images and proprioceptive states carry separate timestamps, allowing controllers to query camera views independently of the control frequency. In particular, the 50\,Hz control rate used for replay does not imply 50 camera frames per second. Appendix~\ref{sec:native} details our 48-task fixed-start physical verification protocol on Quanta X1 Pro/G.

\paragraph{Simulator integrity and reset checks.}
Across all 48 Native-track task configurations on Quanta X1 Pro/G (seed 42), we audit contact initialization, 3\,s of passive settling, actuator response, and episode-reset invariance. All state values remain finite with zero engine warnings, and reset tests confirm that object collision geometry and dynamic emergency states (including activated incident objects in \texttt{RF-09-L4}) remain consistent across resets both before and after event onset. Deformable-garment modeling and mesh verification for \texttt{RF-03} are detailed in Appendix~\ref{sec:native_checks}.

\Needspace{7\baselineskip}
\appendixsubsection{Dual-Perspective Camera Specifications}
\label{sec:suppl_camera}

At every High-Level observation round, the environment renders two unstitched $960 \times 540$ RGB views:
\begin{enumerate}[leftmargin=1.2em, itemsep=2pt]
    \item \textbf{First-Person Head Camera (FPV)}: Simulated Intel RealSense D435 ($y = 1.25$\,m mount height, $69.4^{\circ}$ horizontal FoV, $42.5^{\circ}$ vertical FoV), coupled to torso yaw and controllable head pitch for inspecting labels, digital scales, and tabletop items.
    \item \textbf{Third-Person Site Cameras (3PV / CCTV)}: Fixed elevated room-corner or outdoor pole cameras ($2.5$--$3.5$\,m indoor height; $3.0$--$8.0$\,m outdoor height; $2.8$--$8.0$\,mm equivalent focal lengths), switchable across zones to provide global context around occluding partitions.
\end{enumerate}

\appendixsubsection{Catalog of the 12 Scenes Across Five Domains}
\label{sec:suppl_environments}

\begin{figure}[!p]
  \centering
  \includegraphics[height=0.83\textheight,width=\linewidth,keepaspectratio]{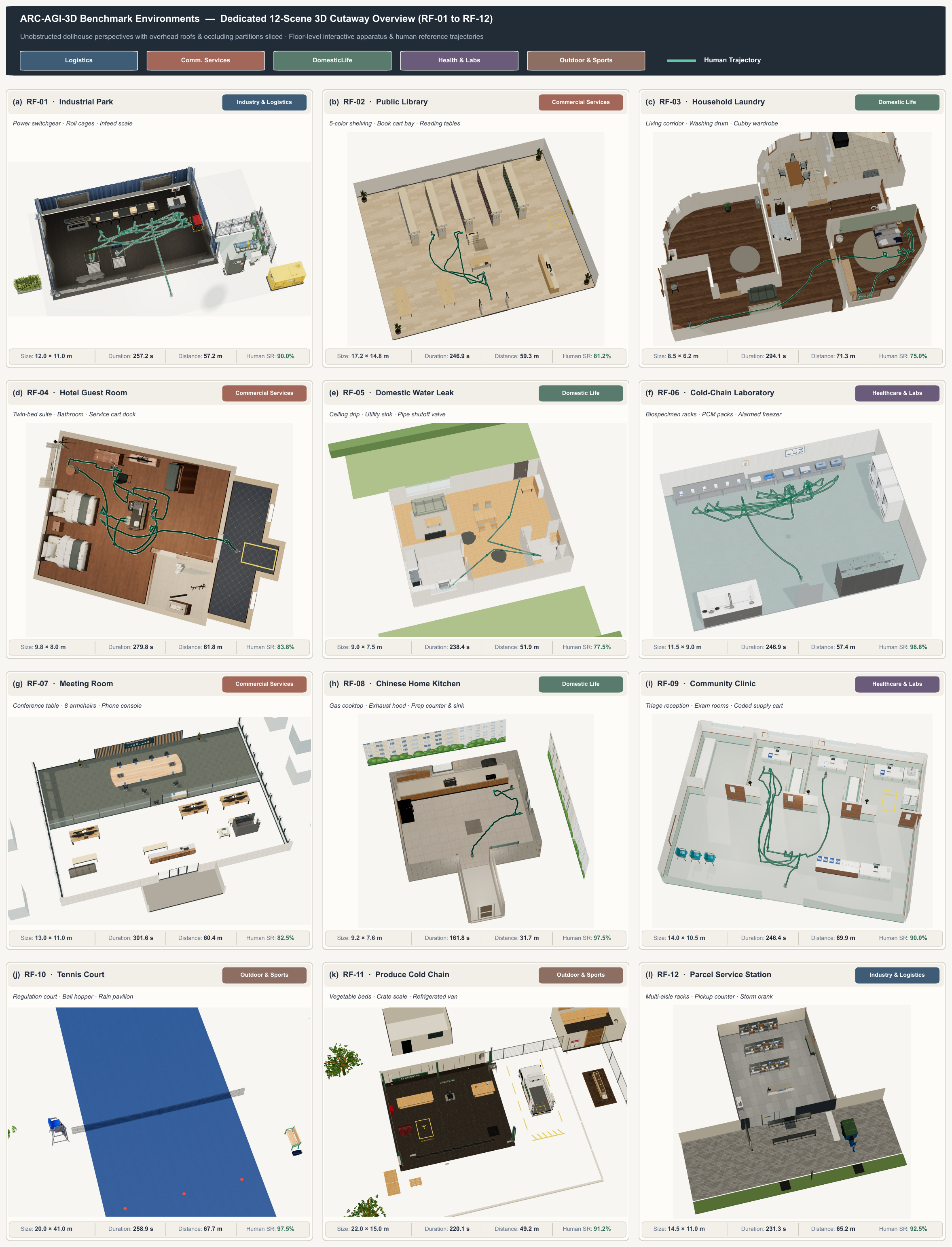}
  \caption{\textbf{Overview of the 12 ARC-AGI-3D Environments (\texttt{RF-01}--\texttt{RF-12}).}
  Ceiling-off and roof-removed 3D dollhouse cutaways exposing interior layouts, interactive objects, and representative human trajectories across all five deployment domains: Industry \& Logistics (\texttt{RF-01}, \texttt{RF-12}), Commercial Services (\texttt{RF-02}, \texttt{RF-04}, \texttt{RF-07}), Domestic Life (\texttt{RF-03}, \texttt{RF-05}, \texttt{RF-08}), Healthcare \& Laboratories (\texttt{RF-06}, \texttt{RF-09}), and Outdoor \& Sports (\texttt{RF-10}, \texttt{RF-11}). Green curves show successful first-attempt human reference routes.}
  \label{fig:appendix_12scene_overview}
\end{figure}

Figure~\ref{fig:appendix_12scene_overview} illustrates all 12 interactive 3D scenes across five deployment domains, with dimensions in meters and L1--L4 task summaries:
\begin{itemize}[leftmargin=1.1em, itemsep=1.5pt]
    \item \textbf{Industry \& Logistics}:
      \texttt{RF-01 Industrial Park} ($12.0\times 11.0$): substation, gate console, conveyor, digital scale, exception bin, roll cages (L1 power \& gate; L2 parcel sorting; L3 weight audit \& exception routing; L4 sorting under breaker trip).
      \texttt{RF-12 Parcel Service Station} ($14.5\times 11.0$): storage racks, pickup monitor, return bin, storm awning (L1 dynamic pickup code; L2 overdue return audit; L3 misplaced + overdue audit; L4 audit under storm alert).
    \item \textbf{Commercial \& Public Services}:
      \texttt{RF-02 Public Library} ($17.2\times 14.8$): five color-coded bookshelf ranges, reading tables, return cart, parking bay (L1 chair alignment \& cart docking; L2 color-rule book reshelving; L3 misplaced-book audit \& cart return; L4 reshelving under wastebasket fire).
      \texttt{RF-04 Hotel Guest Room} ($9.8\times 8.0$): corridor cart dock, keycard lock, twin-bed suite, operable window (L1 cart docking; L2 cup \& towel replacement; L3 full suite turnover \& cart return; L4 turnover under rainstorm window closure).
      \texttt{RF-07 Meeting Room} ($13.0\times 11.0$): conference table, eight chairs, credenza, seating chart, desk phone (L1 document \& water placement; L2 setup \& chair alignment; L3 seating-chart deduction; L4 setup with incoming phone interrupt).
    \item \textbf{Domestic Life}:
      \texttt{RF-03 Household Laundry} ($8.5\times 6.2$): apartment corridor, washer, drying rack, bedroom wardrobe (L1 garment stowing; L2 wash cycle \& rack hanging; L3 storage + wash cycle; L4 laundry under breaker trip).
      \texttt{RF-05 Domestic Water Leak} ($9.0\times 7.5$): ceiling leak, sink, bucket, mop, shutoff valve, front door (L1 bucket placement; L2 puddle mopping \& wringing; L3 valve shutoff \& full mopping; L4 mopping with doorbell interrupt).
      \texttt{RF-08 Chinese Home Kitchen} ($9.2\times 7.6$): gas cooktop, main valve, sliding window, kettle, prep counter (L1 gas-leak triage; L2 kettle monitoring; L3 ingredient prep; L4 prep under stove fire alert).
    \item \textbf{Healthcare \& Laboratories}:
      \texttt{RF-06 Cold-Chain Laboratory} ($11.5\times 9.0$): specimen racks, cold boxes, cooling packs, alarmed freezer (L1 vial packing; L2 cooling packs \& latching; L3 temperature-manifest matching; L4 packing under freezer alarm).
      \texttt{RF-09 Community Clinic} ($14.0\times 10.5$): triage counter, coded bins, Exam Rooms A/B, mobile cart, call console (L1 chart delivery; L2 coded supply routing; L3 cart restock \& docking; L4 restocking under patient call).
    \item \textbf{Outdoor \& Sports}:
      \texttt{RF-10 Tennis Court} ($20.0\times 41.0$): regulation court, hopper, cones, tactical whiteboard, rain shelter (L1 ball collection; L2 diagram-guided cone layout; L3 combined ball \& cone setup; L4 setup under rain shelter alert).
      \texttt{RF-11 Produce Cold Chain} ($22.0\times 15.0$): vegetable beds, tool shed, crate scale, crates, refrigerated van (L1 crate unloading \& handcart return; L2 lettuce harvesting; L3 5.0\,kg weighed order \& loading; L4 harvest under scale calibration fault).
\end{itemize}

\renewcommand{\floatpagefraction}{0.80}

\clearpage
\appendixsubsection{Semantic-Slot Annotation Protocol}
\label{sec:suppl_difficulty_math}
\label{sec:suppl_tasks}
\label{sec:suppl_abstraction_math}

For Equation~\eqref{eq:semantic_implicitness} in Section~\ref{sec:formatting}, each standard instruction is segmented into semantic slots across six categories: \emph{actions}, \emph{objects}, \emph{destinations}, \emph{quantities}, \emph{states}, and \emph{rules} ($N_i$ reference slots).
Two annotators independently align each paired abstract instruction to count explicitly preserved or equivalently paraphrased slots ($N_i^{\mathrm{abs}}$), resolving all disagreements by consensus prior to release.
Weighting all 48 instruction pairs equally yields a mean implicitness rate of \textbf{66.49\%}. Slot counts quantify prompt-level detail omission across L1--L4 rather than the behavioral difficulty of individual clues, which depends jointly on scene visibility, prerequisites, and task horizon.

\FloatBarrier
\appendixsection{Harness Token Expenditure \& Runtime Latency Analysis}
\label{sec:suppl_harness_cost}

\appendixsubsection{Call Volume and Amortized Token Efficiency}
\label{sec:suppl_token_cost}

Table~\ref{tab:suppl_efficiency_authentic} reports task completions, logical calls per task, tokens per call, and amortized tokens per completed task across the 96 independent tasks. We count tokens from only the final provider attempt per logical call, computing \textbf{Tokens / Call} as total tokens divided by total calls. \textbf{Tokens / Succ.} includes tokens spent on failed episodes and is reported as \texttt{N/A} when no task succeeds; generalist CLI agents (Codex CLI and Claude Code) execute as closed MCP subprocesses that do not expose comparable per-call provider token logs (shown as dashes; available call counts for Codex CLI appear in Table~\ref{tab:suppl_timing_profile}).

\begin{table}[htbp]
    \centering\footnotesize
    \caption{\textbf{Computational Efficiency, Call Volume, and Amortized Token Consumption on the 96 Independent Tasks.}
    \textbf{Calls / Task} reports mean logical model invocations per episode; \textbf{Tokens / Call (K)} and \textbf{Tokens / Succ.\ (M)} denote thousands of tokens per logical call and millions of total tokens amortized per completed task (counting only the final provider attempt of each logical call). Dashes denote unavailable CLI measurements. N/A indicates zero successes.}
    \label{tab:suppl_efficiency_authentic}
    \label{tab:suppl_efficiency_extended}
    \setlength{\tabcolsep}{4pt}
    \begin{tabular*}{\textwidth}{@{\extracolsep{\fill}}lrrrr@{}}
        \toprule
        Model / Harness Configuration & Succ.\ / 96 & Calls / Task & Tokens / Call (K) & Tokens / Succ.\ (M) \\
        \midrule
        \multicolumn{5}{l}{\textit{Base Multimodal LLMs (Minimal Harness H0)}} \\
        DeepSeek V4.1-Flash~\citep{deepseekai2026deepseekv41flash} & 3/96 & 81.46 & 8.95 & 23.342\,M \\
        GPT-6 Astra~\citep{openai2026gpt6astra} & 17/96 & 98.90 & 3.83 & 2.142\,M \\
        Claude Fable 5.1~\citep{anthropic2026claudefable51} & 15/96 & 86.58 & 6.85 & 3.795\,M \\
        Claude Opus 5.5~\citep{anthropic2026claudeopus55} & 10/96 & 85.82 & 6.00 & 4.946\,M \\
        Qwen3.5-27B~\citep{qwen2026qwen35} & 1/96 & 29.73 & 7.68 & 21.906\,M \\
        Qwen3.6-27B~\citep{qwen2026qwen36} & 0/96 & 43.50 & 4.56 & N/A \\
        \midrule
        \multicolumn{5}{l}{\textit{Generalist MCP CLI \& Specialized Agent Harnesses}} \\
        Astra (Codex CLI)~\citep{openai2025codexcli} & 39/96 & --- & --- & --- \\
        Opus 5.5 (Claude Code)~\citep{anthropic2025claudecode} & 24/96 & --- & --- & --- \\
        Continual Harness~\citep{karten2026continual} & 23/96 & 162.90 & 10.04 & 6.824\,M \\
        \textbf{VISTA}~\citep{han2026vista} & \textbf{44/96} & \textbf{65.70} & \textbf{24.93} & \textbf{3.574\,M} \\
        \bottomrule
    \end{tabular*}
\end{table}
Among H0 configurations, Astra completes $17/96$ tasks at $2.142$\,M tokens per success ($3.83$\,K tokens/call), compared with $3.795$\,M for Fable~5.1, $4.946$\,M for Opus~5.5, $21.906$\,M for Qwen3.5-27B, and $23.342$\,M for DeepSeek V4.1-Flash. VISTA completes $2.59\times$ as many tasks as H0 Astra ($44/96$ vs.\ $17/96$) with $33.6\%$ fewer calls per episode ($65.70$ vs.\ $98.90$), but spends more tokens per call ($24.93$\,K vs.\ $3.83$\,K; $\approx 1.64$\,M vs.\ $0.38$\,M per episode) and more amortized tokens per success ($3.574$\,M vs.\ $2.142$\,M). Continual Harness uses $6.824$\,M tokens per success across $162.90$ calls/task. Because configurations differ in inference expenditure, a compute-matched ablation would be required to isolate the contribution of visual memory.

\Needspace{9\baselineskip}
\appendixsubsection{Model Calls and Simulator Timing}
\label{sec:suppl_latency}

Table~\ref{tab:suppl_timing_profile} compares wall time, model calls, and simulator step latency across the four GPT-6 Astra harness configurations on the 96 independent tasks. A single decision can invoke multiple model calls, so the 150-decision limit permits more than 150 calls. The Codex CLI timing counts do not supply the missing per-call token logs in Table~\ref{tab:suppl_efficiency_authentic}.

\begingroup
\setlength{\intextsep}{7pt}
\begin{table}[H]
    \centering\small
    \captionsetup{skip=4pt}
    \caption{\textbf{Wall Time and Simulation Costs Across GPT-6 Astra Harnesses (96 Independent Tasks).}
    All four columns use the GPT-6 Astra backbone. We normalize wall time by model calls and local simulation time by environment steps.}
    \label{tab:suppl_timing_profile}
    \label{tab:suppl_latency}
    \setlength{\tabcolsep}{6pt}
    \begin{tabular*}{0.88\linewidth}{@{\extracolsep{\fill}}lrrrr@{}}
        \toprule
        Execution Metric & Astra (H0) & Codex CLI & Continual & VISTA \\
        \midrule
        Mean Wall Time / Trial & 2,539.4\,s & 2,860.2\,s & 4,384.9\,s & 3,884.5\,s \\
        Model Calls / Trial & 98.9 & 74.2 & 162.9 & 65.7 \\
        Wall Time / Call & 25.7\,s & 38.5\,s & 26.9\,s & 59.1\,s \\
        Physics \& Render / Env. Step & 34\,ms & 35\,ms & 36\,ms & 35\,ms \\
        Primary Overhead & Model API & Subprocess & Model API & Memory RPC \\
        \bottomrule
    \end{tabular*}
\end{table}
\endgroup

Wall time averages $25.7$--$59.1$\,s per model call. Physics and rendering take $34$--$36$\,ms per environment step. The different denominators preclude estimating the fraction of total time spent on inference from these means alone.

\FloatBarrier
\appendixsection{Evaluation Prompts and Model Settings}
\label{sec:suppl_prompts}

The boxes below condense the benchmark-authored instructions recorded with the High-Level track runs. Repeated interaction rules are shown once; runtime goals and observation IDs are placeholders. Native CLI clients retain their default system prompts.

\newcommand{\promptbox}[1]{%
  \begin{tcolorbox}[enhanced, before skip=4pt, after skip=4pt, colback=black!3, colframe=black!35, boxrule=0.5pt, arc=2pt, left=6pt, right=6pt, top=4pt, bottom=4pt]
    \ttfamily\footnotesize\setlength{\baselineskip}{10.5pt}\raggedright #1
  \end{tcolorbox}}

\appendixsubsection{Shared Interaction Instructions}
\label{sec:suppl_prompts_shared}
The same action vocabulary and public-view restrictions apply across all High-Level configurations. The task-specific Standard or Abstract goal is supplied in the HUD and observation text.

\promptbox{%
Operate a Unitree G1 using the supplied views to complete the current goal.\\
Receive the head-camera image, selected site-camera image, public HUD,\\
previous action results, and the memory exposed by the current harness.\\
The HUD supplies the goal, energy, elapsed time, and interaction count.\\[4pt]
Submit at most five discrete actions; they execute in order:\\
\quad move: dir = forward/back/left/right; m in [0.05, 2].\\
\quad turn: deg in \{5, 10, 15, 30, 45, 90, -5, -10, -15, -30, -45, -90, 180\}.\\
\qquad Positive turns left; negative turns right.\\
\quad look: deg = 15 (up) or -15 (down).\\
\quad interact: invoke interact on the nearest eligible object within 1.1\,m and +/-60 deg.\\
\qquad May complete an operation, find no eligible object, or fail to finish.\\
\quad wait: s in [1, 15].\\
\quad camera: direction = next; cycle forward through site cameras.\\
\qquad Must be the only action in the batch; no ID selection or reverse.\\[4pt]
Energy starts at 100. Movement costs 1/m; blocking costs 2/s;\\
an unsuccessful interact costs 5; a first-time milestone adds 3.\\
Turning, looking, and waiting do not consume energy. Zero energy fails the level.\\
Task and incident clocks advance during action execution, and pause during\\
thinking and exclusive camera switches; underlying physics may continue.\\
A camera switch consumes one decision step, no interaction, and no energy.\\
Blocking, interact, or a sudden energy change (+3 or -5) interrupts the action batch.\\
The level ends on task completion or at the 150-decision-step cap.\\
When an abnormal event or HUD banner is observed, optionally emit an event\\
notice recording the event label, visible evidence, views/HUD fields, and\\
response actions.\\
Use English for notes and free-text reports.}

\appendixsubsection{H0 Output and Observations}
\label{sec:suppl_prompts_h0}
H0 returns one JSON object without surrounding text. Each request is reconstructed from the current dual-view observation, the agent's own note, and the last 40 steps of action-result text. The \texttt{notices} array is optional; it reports evidence from the current supplied views or HUD, with 1-based action indices referring to the same reply. It does not certify successful execution or event resolution.

\promptbox{%
\{\\
\quad "notes": "<self-generated note, at most 1500 characters>",\\
\quad "actions": [ \ldots{} ],\\
\quad "notices": [\\
\qquad \{"event\_key": "<event label>", "noticed": true,\\
\qquad \ "evidence": "<current visible evidence>",\\
\qquad \ "evidence\_views": ["ego", "exo"],\\
\qquad \ "evidence\_hud\_fields": ["banners"],\\
\qquad \ "response\_actions": [1],\\
\qquad \ "tool\_preparation\_actions": [], "target\_operation\_actions": []\}\\
\quad ]\\
\}}

For independent trials, the note starts empty. In L2-to-L3 transfer, H0 carries its final L2 note into L3; it does not retain the full L2 conversation.

\appendixsubsection{Harness-Specific Instructions}
\label{sec:suppl_prompts_harness}
The following clauses replace H0's JSON-only response requirement while retaining the shared public observations, action interface, and optional event-notice reporting instruction across all evaluated configurations. Across Codex CLI, Claude Code, VISTA, and Continual Harness, the same optional event-notice fields (event label, visible evidence, views/HUD fields, and response actions) are emitted in the agent's public response or notes rather than H0's strict JSON wrapper. Transfer clauses distinguish persistent knowledge from reset episode budgets.

\paragraph{Generalist CLI agents.}
Codex CLI and Claude Code connect via the MCP bridge; the pending-result rule below summarizes Codex's client-specific waiting adapter.

\promptbox{%
Use arc\_act with 1--5 actions and the latest observation\_id.\\
arc\_observe is cached; it does not reveal extra views or advance the game.\\
Execute at most one action batch per model response and receive both new\\
images before deciding the next batch. Await a pending tool result; do not\\
issue another game action while it is pending.\\
Use native planning, conversation context, and workspace notes.\\
If an action receipt is uncertain, stop and report it; do not replay the action.\\
Independent trial: start without experience from a prior episode.\\
L2-to-L3 transfer: continue the same conversation after L2 success or normal\\
failure; L3 receives fresh game budgets. Retain experience and workspace notes.\\
Stop when the last level ends. Write notes and reports in English.}

\paragraph{VISTA.}
The benchmark task instruction supplements the visual-game prompt and the harness's structured visual memory.

\promptbox{%
Use the latest observation\_id; execute at most one act batch per response.\\
Receive both public views before another batch. No reset or automatic replay\\
of uncertain game actions is available.\\
Build a compact, revisable model of the game and update it from new evidence.\\
Before each game action, briefly state the expected observation; afterward,\\
state all visible changes, expected or otherwise.\\
Keep durable understanding in GUIDE.md; use WORKING.md as a scratchpad.\\
Independent trial: fresh conversation and empty prior-task memory.\\
L2-to-L3 transfer: GUIDE, visual history, and conversation persist;\\
WORKING is archived and cleared. Continue until L3 ends.}

\Needspace{18\baselineskip}
\paragraph{Continual Harness.}
The benchmark instruction specifies strategic guidance alongside the memory, skill, and subagent interfaces; independent trials start with no preloaded task solution.

\promptbox{%
Use take\_actions with the latest observation\_id; at most one environment\\
batch may execute per main-model response. A camera action must be alone.\\
Compare public before/after observations; test hypotheses using task text\\
and action feedback. Recheck a new goal and layout before reusing knowledge.\\
Use memory for small facts, skills for reusable analysis and action\\
batches, and subagents for focused analysis. Calibrate confidence from 1 to 5;\\
revise contradicted entries instead of duplicating them.\\
process\_memory manages facts; process\_skill and run\_skill manage reusable\\
code. The skill sandbox has read-only public state, two images, recent action\\
history, and own-run memory. No imports, filesystem, or network are available;\\
the skill wall-clock cap is 30\,s. It may request one bounded action batch.\\
process\_subagent and run\_subagent register and invoke focused analysis roles;\\
leave allowed\_tools empty and invoke at most one subagent per decision.\\
Independent trial: fresh harness state with no prior episode knowledge.\\
L2-to-L3 transfer: retain learned harness state after L2 success or normal\\
failure; L3 has a fresh environment and budget and may have a different goal.\\
Use English for stored knowledge.}

\appendixsubsection{Model Settings}
\label{sec:suppl_model_settings}
Table~\ref{tab:suppl_model_settings} summarizes the model identifiers and requested reasoning settings recorded with the evaluated High-Level runs. All configurations use environment seed 42, one scored run per instruction variant or transfer pair, and a maximum output budget of 32,768 tokens per model request.

\begin{table}[ht]
  \centering
  \small
  \captionsetup{font=small,skip=3pt}
  \caption{\textbf{Recorded model and client settings.} Effort denotes the requested reasoning setting; \texttt{thinking} denotes Qwen thinking mode. Independent and transfer runs use identical model settings.}
  \label{tab:suppl_model_settings}
  \setlength{\tabcolsep}{6pt}
  \begin{tabular*}{\linewidth}{@{\extracolsep{\fill}}llcc@{}}
    \toprule
    Configuration & Requested model ID & Effort / mode & Execution interface \\
    \midrule
    Astra (H0) & \texttt{gpt-6-astra} & high & H0 \\
    DeepSeek (H0) & \texttt{deepseek-flash} & max & H0 \\
    Fable 5.1 (H0) & \texttt{claude-fable-5-1} & high & H0 \\
    Opus 5.5 (H0) & \texttt{claude-opus-5-5} & high & H0 \\
    Qwen3.5-27B (H0) & \texttt{Qwen/Qwen3.5-27B} & thinking & H0 \\
    Qwen3.6-27B (H0) & \texttt{Qwen/Qwen3.6-27B} & thinking & H0 \\
    \midrule
    Codex (Astra) & \texttt{gpt-6-astra} & high & Codex CLI 0.146.1 \\
    Claude Code (Opus) & \texttt{claude-opus-5-5} & high & Claude Code 2.1.301 \\
    VISTA (Astra) & \texttt{gpt-6-astra} & high & VISTA \\
    Continual Harness (Astra) & \texttt{gpt-6-astra} & high & Continual Harness \\
    \bottomrule
  \end{tabular*}
\end{table}

Qwen3.5-27B and Qwen3.6-27B use \texttt{enable\_thinking=true} with temperature $1.0$, \texttt{top\_p} $= 0.95$, and \texttt{top\_k} $= 20$. Sampling parameters absent from an archived request use provider or client defaults. These evaluations report complete system configurations---including prompts, memory, tools, output parsing, and stopping behavior---under a single scored run on seed 42.

\clearpage
\appendixsection{Native-Track Physical Verification}
\label{sec:native}

\begin{figure}[htbp]
\centering
\newcommand{\graspframe}[2]{%
  \begin{minipage}[t]{.244\linewidth}
  \centering
  \includegraphics[trim=230bp 98bp 230bp 76bp,clip,width=\linewidth]{pic/native-grasp-#1.png}\par
  \vspace{2pt}{\small #2}
  \end{minipage}}
\graspframe{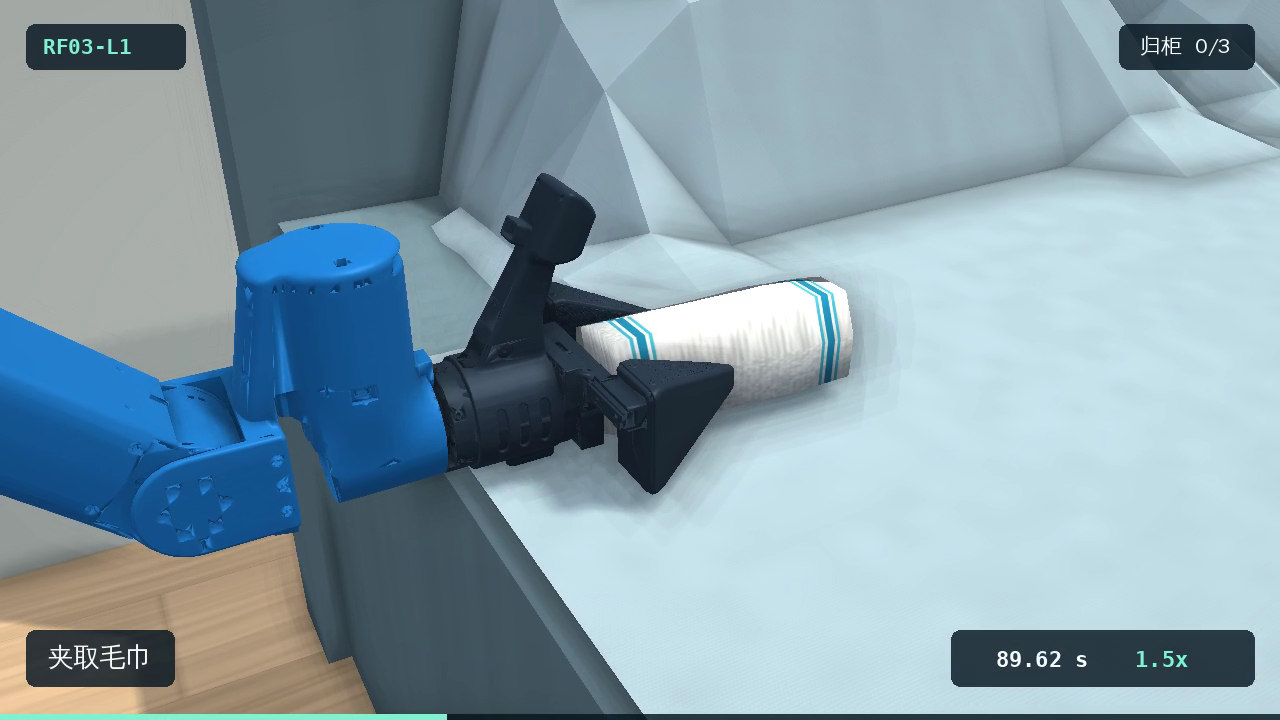}{\textbf{(a)} Grasp, 89.62\,s}\hfill
\graspframe{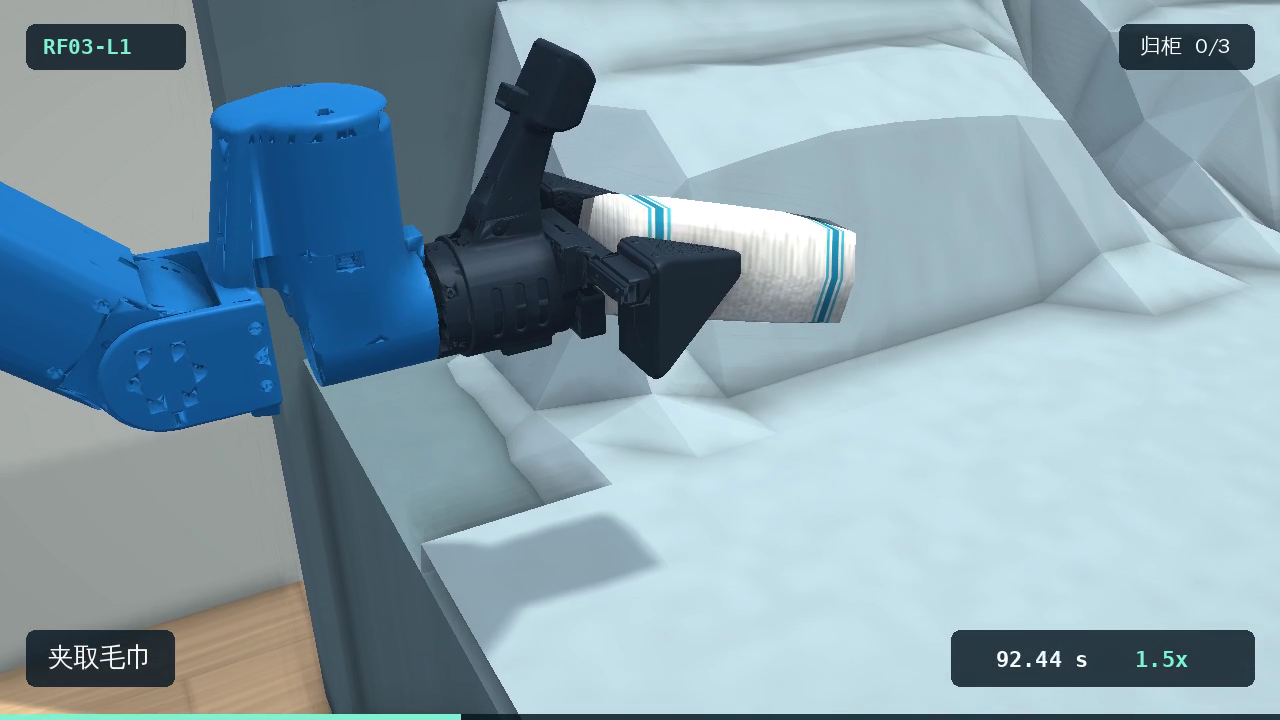}{\textbf{(b)} Lift, 92.44\,s}\hfill
\graspframe{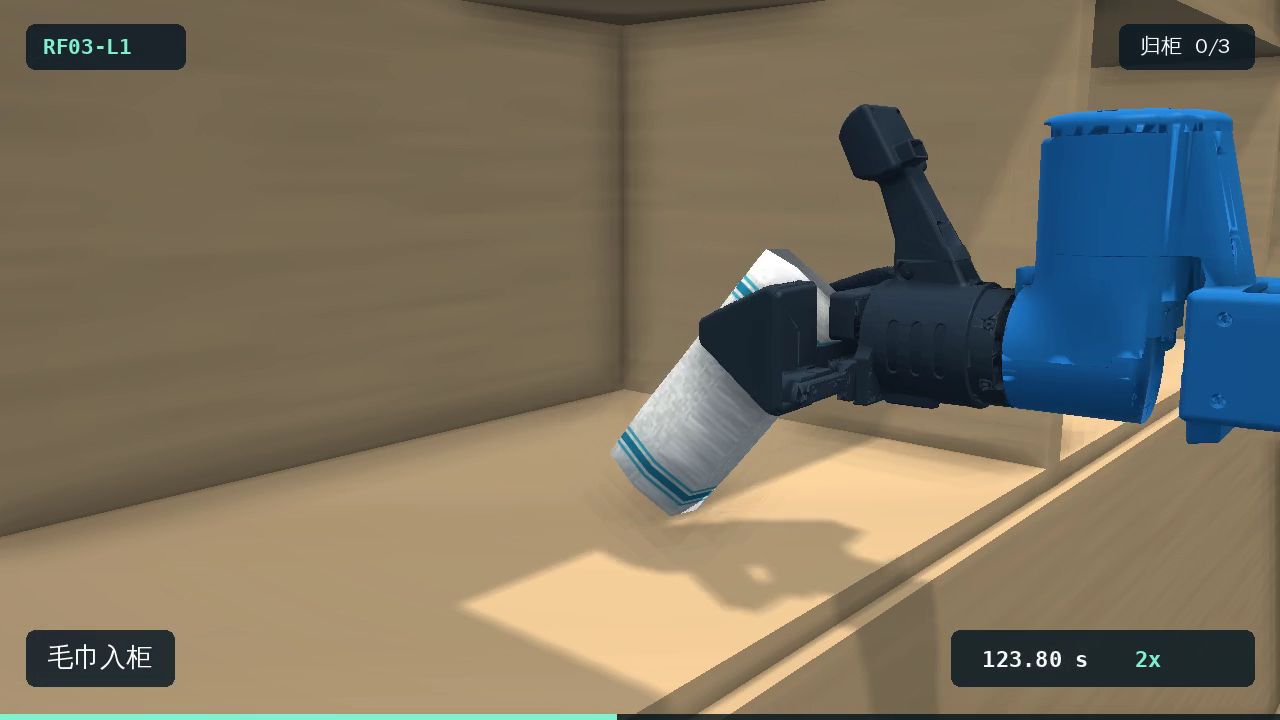}{\textbf{(c)} Lower, 123.80\,s}\hfill
\graspframe{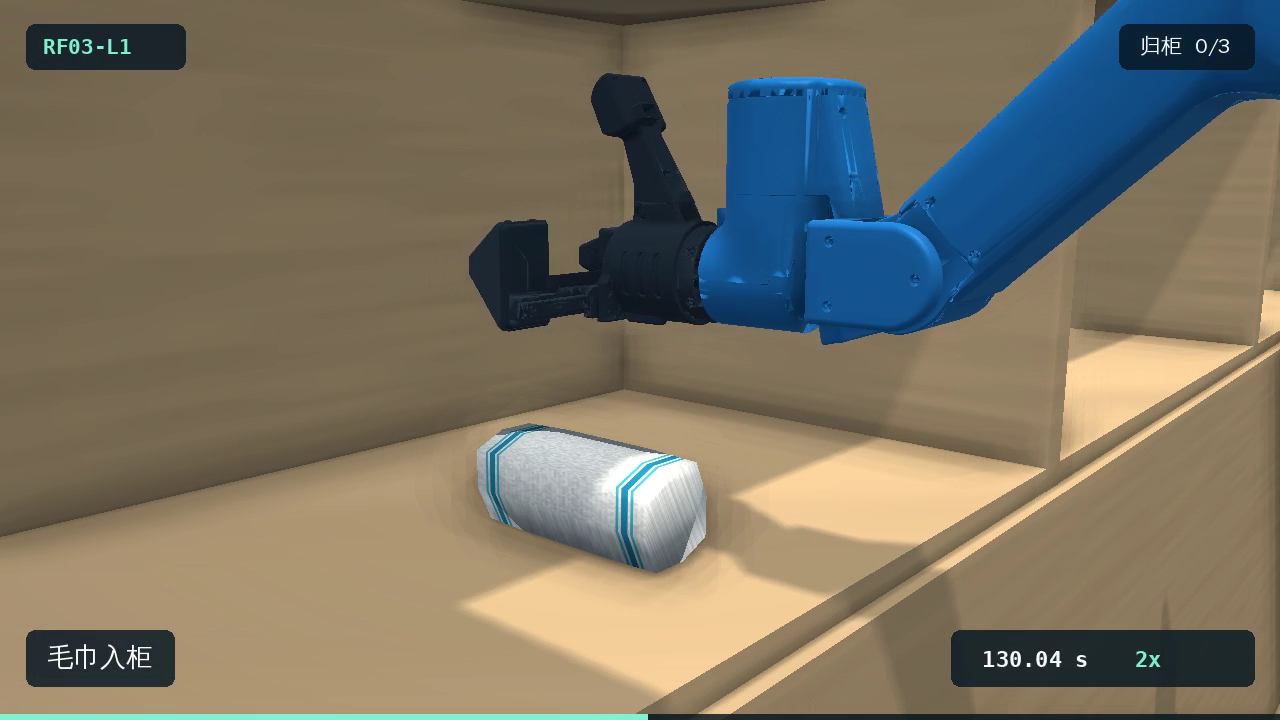}{\textbf{(d)} Released, 130.04\,s}
\caption{\textbf{Native-track deformable manipulation in \texttt{RF-03-L1}.} A Quanta X1 Pro/G grasps, lifts, places, and releases a pre-rolled towel from bed to cubby using only native base, joint, and gripper commands at 50\,Hz. External replay views show simulation timestamps; gripper opening begins at 127.40\,s and contact terminates at 127.50\,s. Both fingers maintain geometric contact across all 1,896 samples between close and open commands (37.92\,s), and the cubby supports the towel after release.}
\label{fig:native_grasp}
\end{figure}

\appendixsubsection{Fixed-Start Replay and Stability Checks}
\label{sec:native_replay}
Because existing end-to-end visuomotor models do not yet cover all 48 multi-room mobile-manipulation tasks, autonomous observation-only robotic benchmarking on the Native track is released as an open community track.
Prior to release, we confirm fixed-start physical solvability and evaluator soundness across all 48 Native-track tasks (uniformly on seed 42) using Quanta X1 Pro/G as the representative platform: for each task, we refine one reference trajectory using privileged object poses, contacts, and retries during planning, and the standalone evaluator replays only numerical base, joint, and gripper commands at 50\,Hz in a fresh process from the standard spawn.

\paragraph{Simulation setup.}
MuJoCo~4.1.0 runs with an elliptic friction cone and \texttt{impratio}=10. Each 50\,Hz control step comprises ten 2\,ms physics substeps (eight 2.5\,ms substeps in laundry). Finite-state machines track appliance cycles and emergency events. Hotel towels are rigid bodies, whereas laundry garments use deformable volumetric meshes.

\paragraph{Post-release physical gating outside laundry.}
The 44 rigid-body routes span 908,079 of the 1,033,351 control steps in the verified set.
A naive task-logic predicate can trigger while an object is still moving, unsupported, or held by the robot.
Physical verification runs whenever task logic first proposes success: for instance, in \texttt{RF-01-L1}, logic proposed success at step 4,487, whereas the shutter met height and speed tolerances at step 4,577 (1.80\,s later).
Across the 44 rigid-body tasks, physical checks rejected at least one premature proposal on \textbf{31 routes} (median delay from first rejection to acceptance 0.22\,s; range 0.10--11.28\,s).
In 18 routes controllers held constant targets while objects settled, and in 13 they issued further target updates (Table~\ref{tab:native_checks}).

\begin{table}[htbp]
\centering\small
\caption{\textbf{Physical verification rejections outside laundry.} Categories overlap across the 44 rigid-body routes; angular speed excludes balls.}
\label{tab:native_checks}
\begin{tabular*}{0.68\linewidth}{@{}l@{\extracolsep{\fill}}r@{}}
\toprule
Reason for rejection & Routes (of 44) \\
\midrule
Object linear speed $\geq 0.02$\,m/s & 30 \\
Object angular speed $\geq 0.05$\,rad/s & 27 \\
Required support absent & 18 \\
Robot base still moving & 8 \\
Robot still in contact with object & 3 \\
\bottomrule
\end{tabular*}
\end{table}

Once the evaluator accepts completion and the robot base stops, final control targets are held for 2.5\,s (39 routes), 15\,s (four), or 30\,s (one); all 44 routes pass every applicable check across the final 26 samples (0.50\,s).
We also run one 360-step negative-control sequence on each of the 48 tasks at seed 42; none triggers false success (0/48).

\FloatBarrier
\appendixsubsection{Deformable Laundry Manipulation and Mesh Audit}
\label{sec:native_checks}

\paragraph{Task rules.}
In \texttt{RF-03-L1}, each garment must fit entirely inside its designated cubby and, after 0.25\,s without robot contact, remain supported and stable for 1\,s.
In L2, the robot loads the washer, closes the door, runs a 10\,s wash cycle (requiring power and a stable released load, without water-flow simulation), and hangs clean items on the drying rack.
L3 combines storage and washing; L4 adds a timed power outage.

\begin{figure}[htbp]
\centering
\newcommand{\towelpanel}[2]{%
  \begin{minipage}[t]{.244\linewidth}
  \centering
  \includegraphics[trim=140bp 142bp 460bp 148bp,clip,width=\linewidth]{pic/native-towel-#1.png}\par
  \vspace{2pt}{\small #2}
  \end{minipage}}
\towelpanel{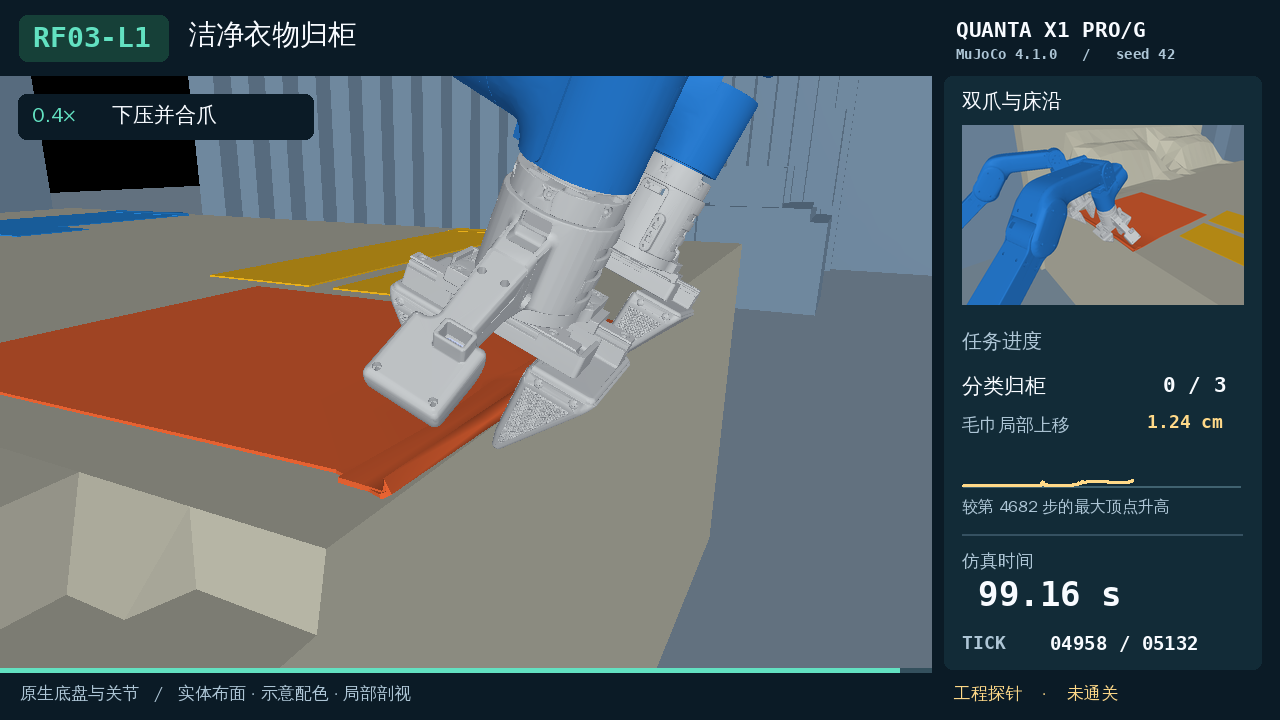}{\textbf{(a)} Grasp, 5.52\,s}\hfill
\towelpanel{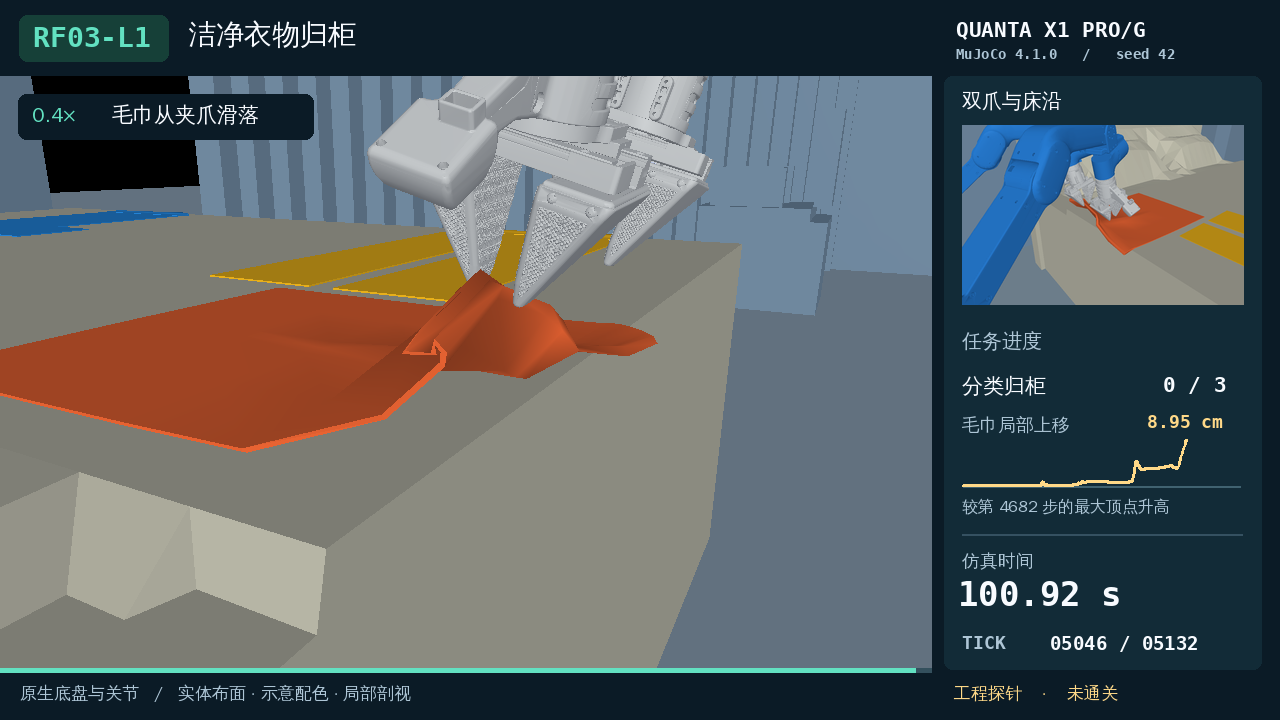}{\textbf{(b)} Peak rise, 7.28\,s}\hfill
\towelpanel{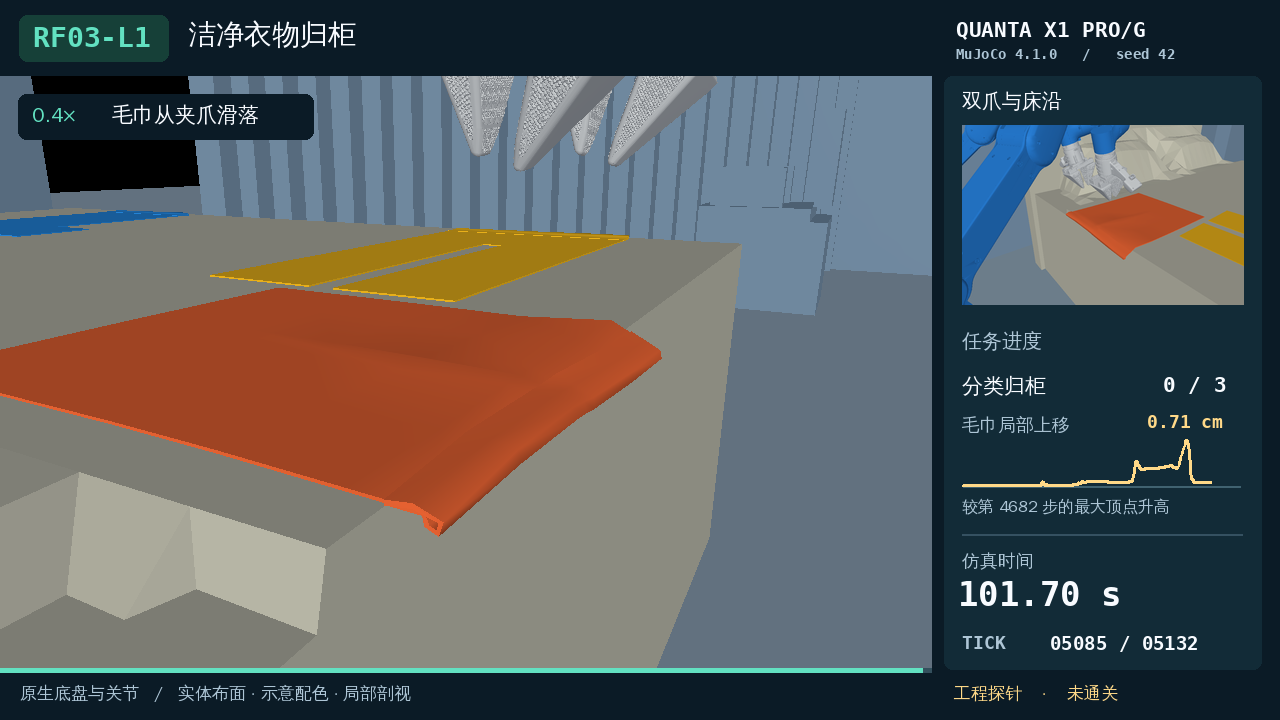}{\textbf{(c)} After slip, 8.06\,s}\hfill
\begin{minipage}[t]{.244\linewidth}
\centering
\includegraphics[width=\linewidth]{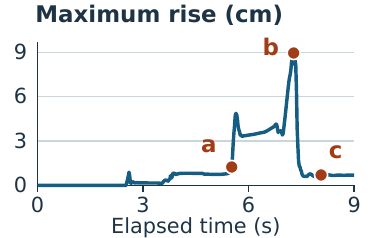}\par
\vspace{2pt}{\small\textbf{(d)} Towel motion}
\end{minipage}
\caption{\textbf{Slip failure under the initial flat-cloth garment model.} (a)--(c) Quanta X1 Pro/G lifts one corner of a flat towel in \texttt{RF-03-L1} before losing contact. (d) Maximum vertical rise over towel vertices relative to step 4,682 ($t=0$); the 8.95\,cm peak precedes contact loss while the bed still supports the towel. Figure~\ref{fig:native_grasp} uses the revised pre-rolled volumetric garment model.}
\label{fig:native_towel}
\end{figure}

\paragraph{Garment model.}
Thin flat-cloth garments readily slip from parallel jaws during corner lifts (Figure~\ref{fig:native_towel}).
In the revised pre-rolled volumetric garment model, each item has 45 vertices and 96 tetrahedra that bend and compress, although fabric layers cannot unfold independently.
We keep mass at 0.17\,kg, raise sliding friction from 0.8 to 1.4, and adjust material stiffness and bed placement; these parameters lack physical textile calibration.

\clearpage
\paragraph{Tetrahedral geometry audit.}
Let $B_t$ hold three fixed-order edge vectors from one vertex of a tetrahedron; a non-positive signed volume ratio $J_t=\det(B_t)/\det(B_0) \le 0$ indicates local mesh inversion.
Under initial full-closure grasp trajectories, all four laundry levels passed their task evaluators, yet \textbf{14 of 16 garments}---every manipulated target item, with two extra items in L2 and L4 untouched---exhibited inversion at 50\,Hz, exposing physical distortion missed by task logic alone.

Reducing commanded finger closure and revising approach and retraction eliminated all inversions across all four levels while passing every task and post-stop check (Table~\ref{tab:rf03_audit}; Figure~\ref{fig:native_grasp}).
Across the 125,272 control steps of the revised routes, 50,280,768 tetrahedral checks at 50\,Hz (including starts) yield minimum $J = 0.546$ (L3), and all four pass a 2.5\,s post-stop hold.
Auditing every 2.5\,ms physics substep confirms all 403,771,392 volume ratios remain strictly positive.

\begin{table}[htbp]
\centering\small
\caption{\textbf{Deformable-garment mesh verification in laundry (\texttt{RF-03}) at 50\,Hz.} Initial and revised columns show garments with any inverted tetrahedron ($J_t \le 0$; L2 and L4 each include one untouched extra item). Steps, grasps, and min.\ $J$ describe revised routes.}
\label{tab:rf03_audit}
\setlength{\tabcolsep}{6pt}
\begin{tabular*}{0.78\linewidth}{@{\extracolsep{\fill}}lrrrrr@{}}
\toprule
Level & Steps & Grasps & Initial & Revised & Min.\ $J$\\
\midrule
L1 & 12,853 & 3 & 3/3 & 0/3 & 0.775 \\
L2 & 37,256 & 6 & 3/4 & 0/4 & 0.784 \\
L3 & 35,507 & 7 & 5/5 & 0/5 & 0.546 \\
L4 & 39,656 & 6 & 3/4 & 0/4 & 0.738 \\
\bottomrule
\end{tabular*}
\end{table}

\paragraph{Contact and load.}
Across 22 grasps, both fingers maintain geometric contact with the garment across all 51,892 control samples between close and open commands.
Bilateral normal force exceeds $10^{-4}$\,N on 51,891 samples; at one transient frame during initial closure in L4 (step 25,970), only one finger registered positive normal force despite bilateral geometric contact, recovering on the next frame without slip.

\end{document}